\documentclass{article}
\usepackage{iclr2027_conference,times}
\usepackage[T1]{fontenc}

\usepackage{hyperref}
\usepackage{url}
\usepackage{booktabs}
\usepackage{placeins}
\usepackage{longtable}
\usepackage{array}
\usepackage{amsmath}
\usepackage{amssymb}
\usepackage{pgfplots}
\pgfplotsset{compat=1.16}

\title{Measure First: The Noise Floor of an\\
Autonomous Research Loop Dominates\\ Its Accept Rule}

\author{Brian Jalaian\\
Department of Computer Science, University of West Florida\\
\texttt{bjalaian@uwf.edu}
\AND
Venkat R. Dasari\\
DEVCOM Army Research Laboratory}

\iclrfinalcopy
\begin{document}
\maketitle
\lhead{Preprint.}

\begin{abstract}
Autonomous research agents change their code, retrain, evaluate, and keep the
change if the score went up. Recent work proposes better statistical tests for
this keep-or-discard decision. We argue that the first problem is that nobody
measures how noisy the score is, and we measure it in four ways. First, we re-run
one production LLM distillation-and-quantization pipeline, unchanged,
thirty times in each of sixteen settings (480 runs): run-to-run
spread varies 3.7-fold across settings, and the improvement the pipeline's
own authors were chasing cannot be distinguished from this noise. Second, we read the source code of 26 systems: sixteen of
eighteen deployed agent loops keep a change after a single run, and none
enforces a noise estimate in code. Third, we replay eleven decision rules on the
measured runs. A five-run Welch $t$-test reaches 0.180 power at half a standard deviation where the best valid e-process we tried reaches 0.099, and under a true null
with unequal variances it averages 0.047 false-accept (worst 0.073 at a
nominal 0.05); taking an external noise estimate from three runs breaks the
corrected e-process in eleven of sixteen settings.
Fourth, we evaluate the same frozen weights
3,627 times on seven NVIDIA GPU models. Scores move in whole questions, two
GPUs that are each perfectly repeatable still disagree by twenty, and running
inputs one at a time removed the drift in the four cases we tested. Finally, when we replay a hundred decisions, even Welch accepts falsely at least once in about half of loops. We recommend three things. Before trusting any comparison, re-run the unchanged pipeline at least ten times on the hardware the loop
will use, to learn how much the score moves on its own. Decide with a test
that estimates the noise from the runs themselves, such as a Welch $t$-test, rather than one handed a noise level from outside. Report a loop's gain only from runs taken after it stops.
\end{abstract}

\section{Introduction}
\label{sec:intro}

An autonomous research loop changes its own code, retrains, evaluates, and keeps
the change if the score went up. Suppose the score rises by half a point. Did
the change do that, or would re-running the unchanged code have moved the score
as much? The loop cannot tell, and it makes this decision many times,
each one conditioning the next. Recent work has identified this keep-or-discard
decision, the \emph{accept rule}, as the weak
point~\citep{shawn2026pace,sengupta2026sea,huang2025popper} and proposed
anytime-valid statistical tests for it.

We believe the accept rule is the right place to look and the wrong thing to fix
first. Any rule needs to know how much the score moves on its own, its
\emph{noise floor}. However, no deployed loop we surveyed enforces a measurement of it in code. Our
claim is that the missing measurement, not the missing test, is what binds: the
rules loops ship take no measurement and false-accept up to 0.46, while
every rule that estimates the noise from its own runs holds 0.05. We take that measurement in four steps, each answering the question the previous
one raises.

\paragraph{What we did.}
\begin{enumerate}\itemsep0pt
\item \textbf{How noisy is the score?} We re-ran one production LLM pipeline
  (distillation, a hyperparameter search, GPTQ quantization, 8
  benchmarks), unchanged, 30 times in each of 16 settings:
  480 runs. The run-to-run spread varies 3.7-fold across
  settings before quantization and 4.4-fold after it, and the improvement the pipeline's own authors were chasing cannot be
  told from it (Sec.~\ref{sec:floor}).
\item \textbf{Do deployed loops account for it?} We read the source code of
  26 systems. Of 18 deployed loops, 16 keep a change
  after a single run, and none enforces a noise estimate in code; three state a
  noise-aware rule and do not enforce it (Sec.~\ref{sec:survey}).
\item \textbf{Given the measured noise, which rule should a loop use?} We
  replayed eleven accept rules on the real runs. A five-run Welch $t$-test has
  1.8$\times$ the power of the best valid e-process we tried for fewer runs, and stays
  near its nominal level when the two arms have unequal variances. What reliably
  breaks a rule's guarantee is a noise estimate taken from a few runs (Sec.~\ref{sec:rules}).
\item \textbf{Is the noise a property of the code?} We evaluated the same frozen
  weights 3,627 times on 7 GPU models. 13 of 39 model,
  task and GPU combinations never move, others drift by up to 30 questions,
  and running inputs unbatched removed the drift in the four cases we tried
  (Sec.~\ref{sec:hardware}). Part of the noise belongs to the machine, not to the code.
\end{enumerate}

\paragraph{Related work.} That single-run comparisons in machine learning are
unreliable is well established: in deep RL~\citep{henderson2018deeprl,agarwal2021precipice},
supervised benchmarking~\citep{bouthillier2021variance,dodge2019showyourwork},
NLP score reporting~\citep{reimers2017scoredistributions}, LLM
evaluation~\citep{madaan2024quantifyingvariance,miller2024errorbars}, and
leaderboard selection~\citep{sculley2018winnerscurse}. What is new is the
consumer: those papers ask a human to report an error bar, while a loop makes the
comparison itself, many times. \citet{ning2026onerun} make the
complementary measurement, repeating the \emph{implementation} of an idea; we
repeat the \emph{run}. Among the accept-rule proposals, PACE~\citep{shawn2026pace}
opens on our premise almost verbatim and gates on paired \emph{binary}
outcomes, POPPER~\citep{huang2025popper} is distribution-free by construction,
and SEA~\citep{sengupta2026sea} bounds rewards in $[0,1]$. Each gets its noise
scale by bounding the outcome, a trade unavailable to a loop tuning accuracy or
validation loss at fine resolution. Where the metric stays continuous the scale
has to be estimated from repeated runs, and what that estimate costs is the
question this paper answers.

\section{Setup}
\label{sec:setup}

\paragraph{The pipeline.} The system under measurement is a production LLM
pipeline that distils a large teacher into a small student under a LoRA
adapter~\citep{hu2021lora}, tunes the distillation hyperparameters with
Optuna~\citep{akiba2019optuna}, quantizes the result with
GPTQ~\citep{frantar2023gptq}, and reports accuracy on 8 multiple-choice benchmarks. The benchmarks are ARC-Easy (ARC-e), CommonsenseQA (CQA), HellaSwag (HS), MMLU, OpenBookQA (OBQA), PIQA, Social IQA (SIQA) and WinoGrande (WG). Training minimises next-token cross-entropy plus a distillation term. It is the kind of artifact an autonomous loop would be pointed at: a
scalar metric, an expensive run, and a proposal-accept structure.

\paragraph{The replication.} We re-executed this pipeline in each of 16
conditions (8 tasks $\times$ two optimizers, Adam~\citep{kingma2015adam} and
Muon~\citep{jordan2024muon}) to $n=30$ replicates: 480 runs and
960 benchmark evaluations and 7,680 hyperparameter trials, every run
completing and every trial logged. Every run carries a matched pre- and
post-quantization evaluation on NVIDIA B200 GPUs under one pinned harness
(\texttt{lm-eval}~0.4.9.1~\citep{gao2024evalharness,biderman2024trenches} under
vLLM~\citep{kwon2023vllm}, identical \texttt{model\_args}), and every run used the
same code, data, search space and budget. The pipeline does not seed its search. Therefore,
replicates differ in the Optuna draw, in nondeterministic GPU kernels during
training, and in the quantizer's random calibration order (data split, data order
and the Trainer's seed are fixed). That is precisely how a loop re-runs a proposal it has
already written. The data-synthesis stage was not re-executed: one frozen synthetic
dataset is shared by all 480 runs, so our $\sigma$ is that of training,
quantization and evaluation with the data held fixed.

\section{The measured floor}
\label{sec:floor}

\paragraph{The floor differs by condition, and quantization raises it.}
Table~\ref{tab:floor} gives the mean and replicate SD of every condition at
$n=30$; Figure~\ref{fig:floor} in Appendix~\ref{app:floor} plots all
16 with bootstrap CIs. Before quantization the tightest condition (MMLU/adam)
sits at 0.086 accuracy points and the widest (WG/adam) at 0.32, a
ratio of 3.7$\times$ (95\% bootstrap CI for that pair 2.5--5.2), with a median of 0.124. After quantization the
SDs run from 0.21 to 0.89 (median 0.55). Which condition is
``tightest'' depends on the unit: in items (Table~\ref{tab:floor}) it is
OBQA/adam at 0.52 items, while MMLU/adam is 12.0, because an
item SD grows with the size of the evaluation set. Across tasks, points are the fair
comparison; for reading whether one run's gain is one question or thirty, items are,
and Sec.~\ref{sec:hardware} uses them. Either way, a fixed threshold (``keep it if it
gained 0.5 points'') is a different test in every condition: before
quantization that gain is 5.8$\sigma$ in MMLU/adam and 1.57$\sigma$
in WG/adam, and after it 2.4$\sigma$ to 0.6$\sigma$. Two runs of
identical code, in the same condition, differ by at least 0.5 points in the
candidate's favour 1.8\% of the time before quantization, on average (never in seven conditions, 11.8\% on WG/adam), and 21.6\% after.

\paragraph{The effect being chased is smaller than the noise.} Write $\rho$ for the ratio of the effect a proposal is expected to
produce to the run-to-run SD of the quantity it is read from. When $\rho \gg 1$
the cheap rule is fine and statistics are a tax; when $\rho \lesssim 1$ a single
run cannot separate an improvement from luck. The comparison this pipeline's
authors were making, the optimizer's effect on the quantization gap, averages
0.113 accuracy points in absolute value over tasks, against a median
replicate SD of 0.552 points on the same quantity (the gap differences
two noisy accuracies, so it is noisier than accuracy's 0.124), so
$\rho = 0.20$.
That is consistent with noise alone: with no true difference the same unsigned
estimator averages 0.21 (permutation $p=0.48$), the signed mean effect, Muon minus Adam, is $+0.02$ with SE 0.10 in units of that SD, and a conservative 95\% upper bound
on the true mean absolute effect is 0.51. At 30 runs per arm the
experiment bounds its own headline effect rather than detecting it, and taking $\rho=0.20$ at face value, a loop comparing one run per arm would get the sign right
56\% of the time. \citet{heineman2025signalnoise} define a
signal-to-noise ratio for evaluation and raise it by improving the benchmark;
$\rho$ is the same shape measured over re-execution of the whole pipeline.

\paragraph{``So seed your runs.''} A replicate differs from its neighbour in the
hyperparameter draw, in training nondeterminism, in the quantizer's calibration order
and in evaluation. The first is seedable, and seeding it is only a partial cure:
with the search's sampler seeded identically, ten replicates in each of four
conditions selected byte-identical hyperparameters, and the pre-quantization variance
was 0.61 of the unseeded variance (95\% interval 0.32--1.36), from
0.09 on HS/adam to 0.71 on CQA/muon; the post-quantization ratio was 0.93 (0.53--1.83). Only HS/adam's interval excludes one. A seed does not reach evaluation either: over the 39 fixed-weight cells of Sec.~\ref{sec:hardware}, the median cell that moves at all contributes 0.024 points of standard deviation with
nothing varying but the kernels. Matched on this pipeline's student, card and the three shared tasks, that term is 0.89\% to 16.5\% of the pipeline's pre-quantization
variance, largest on ARC-e/adam. So seeding can help, clearly so here only on HS/adam, and cannot reach zero.
Unbatched evaluation removes the evaluation term: in the four moving arms we re-ran one sequence at a time, it vanished (Sec.~\ref{sec:hardware}).

\paragraph{Five runs is a draw, not a measurement.} The same data answer the
question a practitioner actually faces: how deep does a calibration have to be?
We take the first five replicates of each condition (the depth a careful
study would report) and compare them against the $n=30$ estimate and its
bootstrap interval. Then 6 of 16 five-replicate SDs fall \emph{outside} the
95\% CI of the deep estimate, 3 of them understating the noise and
3 overstating it. It moves in both directions, so this is imprecision
rather than a correctable bias, and these five are one subset: a random five falls outside 47\% of the time (26\% under, 21\% over). At $k=3$ the median $\hat\sigma/\sigma$ ratio runs
from 0.61 to 1.11 across conditions and the probability of being
off by more than 25\% averages 0.63, matching the 0.64 that the
$\chi^2$ sampling distribution of $\hat\sigma$ predicts for normal data, so a
three-run calibration can be sized in advance from theory, and no surveyed system does.
Deeper subsets look better than they are because each is part of its own reference: at $k=15$, in-sample gives 0.10 and a disjoint split 0.43 (normal theory for two disjoint SDs: 0.35). The calibrations in Sec.~\ref{sec:sigma-calibration} come from these runs, so its costs are lower bounds.

\begin{table}[t]
\centering
\caption{Measured noise floor at $n=30$ per condition: mean and replicate
SD of full-precision accuracy for each task under each optimizer, in accuracy points
and, beside it, in items (the SD times that task's $N$), then the replicate SD of the
same runs after GPTQ quantization. Per-condition bootstrap intervals are in
Appendix~\ref{app:floor}.}
\label{tab:floor}
\small
\setlength{\tabcolsep}{4.5pt}
\begin{tabular}{@{}lrrrrrrrr@{}}
\toprule
& \multicolumn{4}{c}{Adam} & \multicolumn{4}{c}{Muon} \\
\cmidrule(lr){2-5}\cmidrule(lr){6-9}
Task & Mean & SD & items & GPTQ SD & Mean & SD & items & GPTQ SD \\
\midrule
ARC-e & 71.04 & 0.09 & 2.2 & 0.89 & 71.08 & 0.11 & 2.5 & 0.62 \\
CQA & 73.83 & 0.13 & 1.6 & 0.75 & 73.78 & 0.24 & 3.0 & 0.69 \\
HS & 71.44 & 0.12 & 11.9 & 0.21 & 71.57 & 0.11 & 10.7 & 0.23 \\
MMLU & 62.36 & 0.09 & 12.0 & 0.46 & 62.34 & 0.09 & 13.3 & 0.44 \\
OBQA & 39.05 & 0.10 & 0.5 & 0.74 & 39.20 & 0.17 & 0.9 & 0.66 \\
PIQA & 77.03 & 0.15 & 2.7 & 0.23 & 76.97 & 0.14 & 2.6 & 0.33 \\
SIQA & 47.20 & 0.11 & 2.2 & 0.49 & 47.19 & 0.13 & 2.6 & 0.51 \\
WG & 68.52 & 0.32 & 4.0 & 0.59 & 68.56 & 0.23 & 3.0 & 0.59 \\
\bottomrule
\end{tabular}
\end{table}

\paragraph{The optimized proxy does not track the reported metric.} The search minimises a
validation loss, not benchmark accuracy, and within conditions the two are uncorrelated:
$r=+0.075$ pooled over the 480 runs, per condition from $-0.64$ to
$+0.78$ (Appendix~\ref{app:proxy}).

\section{How deployed loops actually decide}
\label{sec:survey}

Section~\ref{sec:floor} shows the noise is large and uneven. Here we ask whether
the loops people actually run take it into account.
We surveyed 26 systems (18 deployed autonomous-research loops,
3 benchmarks that define the protocol those loops are scored under, and
5 proposed accept rules) in four strata. Each stratum was drawn to exhaustion
from a stated frame: three community indexes of autoresearch systems for the
loops, the agentic-research literature for the benchmarks, and forward citation
and arXiv search for the proposed rules. The frames are incomplete, so the sample
is not exhaustive of the field. Every entry was read from
primary source: a repository cloned and inspected with line numbers at a named
commit, or a method section read in full text.  The sample spans the community anchor and its
ports~\citep{karpathy2026autoresearch}, published research agents
(AI-Scientist~\citep{lu2024aiscientist}, AIDE~\citep{jiang2025aide},
MLAgentBench~\citep{huang2024mlagentbench}, AlphaEvolve~\citep{novikov2025alphaevolve}
and others), one deployed in-production loop~\citep{wu2026closingtheloop}, the
benchmarks that define the protocol~\citep{chan2025mlebench,wijk2025rebench,starace2025paperbench},
and the proposed accept rules~\citep{jain2026spaceautoresearch,roth2026autoflresearch,shawn2026pace,sengupta2026sea,huang2025popper}.
Every entry, with the commit read and the file-and-line evidence behind its
verdict, is in Appendix~\ref{app:accept-rules}. \citet{ding2026verificationgap} independently
survey 24 runnable systems on a coarser \emph{verification} axis and
\citet{ren2026whatsmissing} systematize 56; both report compatible headlines.
We ask specifically what the accept rule is, and read it from source.

Four of the 18 are the community anchor and three ports of it, but
twelve of the remaining fourteen still commit on a single run, so
the headline does not rest on that lineage. Over all 18: 16 commit on a single run of the
candidate; 0 compute any variance estimate in the accept path; and 0
apply any multiplicity correction across the trial sequence. A uniform grep for
every correction procedure we could name returned zero hits in every repository.

\paragraph{The interesting finding is not that everyone uses one run.} It is that
the practitioner community has independently rediscovered the problem, written
the fix down, and not wired it in. 3 of the 18 loops state a
noise-aware accept rule and 0 of those 3 enforce it in the
shipped loop: one implements a complete bootstrap gate that the agent-facing
instruction file never invokes; one tells the agent, in its prompt, to keep a
change only if the gain exceeds a measured \texttt{noiseFloor}, and stores and
type-validates that value without any code comparing it to a metric; one computes a median-absolute-deviation confidence score that its
own README calls advisory and says never auto-discards. Where a noise scale
does reach a decision it is a constant: one system subtracts a hard-coded
$0.1$ (ten accuracy points) from the incumbent's score, with a default of
one run per candidate and the gate off by default. The survey reads what is
coded, so ``enforce'' means that code applies the rule. A rule stated only in a
prompt may still shape what an agent does, and how often agents follow such a
rule is a separate measurement that we did not make.

\paragraph{Exactly one surveyed accept rule estimates its noise scale from
replicates.} Of the 18 deployed loops, zero do. Of the 5 proposals, one
estimates $\sigma$ from $K=10$ baseline runs and verifies each accepted configuration on
10 further runs. It is the only surveyed gate whose validity rests on a replicate estimate,
and a 10-run $\hat\sigma$ is off by more than 25\% 0.29 of the time on normal data
($\chi^2$, as in Sec.~\ref{sec:floor}); by analogy with a Ladder margin of $2\sigma$ (Sec.~\ref{sec:sigma-calibration}), a margin that wide should absorb that error by
giving up power rather than level.

\section{Accept rules, replayed on the real runs}
\label{sec:rules}

The loops do not measure the noise (Sec.~\ref{sec:survey}). Suppose one did:
which accept rule should it then use?
We replay eleven accept rules over the measured pools: what loops ship (best-of-1,
and peeking at a growing pool without correction); the $\sigma$-free classical
options (a fixed-$n$ Welch $t$~\citep{welch1947generalization}, Bonferroni-corrected
peeking, and AdaStop~\citep{mathieu2024adastop}, a group-sequential permutation
test); the margin rules descended from the Ladder~\citep{blum2015ladder} and its
adaptive-data-analysis setting~\citep{dwork2015reusableholdout}, a loop reading
one benchmark to choose its next move being a reused holdout; and a
Robbins normal-mixture e-process~\citep{robbins1970lil,howard2021confseq,ramdas2023savi},
the textbook anytime-valid gate for a continuous metric with known scale, both as
it is naturally written and corrected. It is not any surveyed proposal's gate:
those bound the outcome instead (Sec.~\ref{sec:intro}). Classical racing and best-arm identification
\citep{maron1993races,evendar2006actionelim} eliminate arms under a fixed
confidence budget; a loop instead presents one candidate against one
incumbent, which is what we replay. AdaStop is enumerated exactly ($N{=}2$
scores per agent per interim, $K{=}4$ interims), in its published two-sided form
and a one-sided variant. A decision is a comparison
of a candidate against an incumbent. The incumbent's runs are drawn from a
condition's real $n=30$ pool and the candidate's from the same pool shifted by
a known $\Delta$ in units of that condition's own SD, so $\Delta=0$ is an exactly
true null. Within a column every rule sees the same draws, $\alpha=0.05$, candidate horizon
$k_{\max}=8$, 5 incumbent runs, and 60,000 trials per
cell, each drawing its condition at random.

\begin{table}[t]
\centering
\caption{Eleven accept rules replayed over the real $n=30$ pools,
$\alpha=0.05$, pooled over 16 conditions. ``$\sigma$'' says whether
the rule consumes an \emph{externally supplied} noise scale. Power is at $\Delta$
in units of the condition's own SD; ``cand'' is mean candidate runs at
$\Delta=0$, the cost a loop pays almost all the time, and ``tot'' adds the
incumbent runs, which AdaStop must re-draw at each interim rather than reuse.
The last false-accept column estimates the noise scale from three runs instead
of knowing it. Blocks: shipped; $\sigma$-free; plug-in $\sigma$. Every rate has
Monte-Carlo SE at most 0.002.}
\label{tab:rules}
\small
\setlength{\tabcolsep}{4pt}
\begin{tabular}{@{}llrrrrrr@{}}
\toprule
& & \multicolumn{3}{c}{oracle $\sigma$} & $\hat\sigma(k{=}3)$ & \multicolumn{2}{c}{runs} \\
\cmidrule(lr){3-5}\cmidrule(lr){6-6}\cmidrule(lr){7-8}
Rule & $\sigma$ & false-acc. & pw@$0.5\sigma$ & pw@$1\sigma$ & false-acc. & cand & tot \\
\midrule
best-of-1 \emph{(what loops ship)} & none & 0.458 & 0.672 & 0.833 & 0.462 & 1.00 & 6.00 \\
naive peeking & none & 0.114 & 0.319 & 0.594 & 0.112 & 3.23 & 8.23 \\
Ladder, parameter-free & none & 0.251 & 0.570 & 0.831 & 0.251 & 5.00 & 10.00 \\
\midrule
\textbf{Welch $t$, $k=5$} & none & 0.046 & 0.180 & 0.422 & 0.045 & 5.00 & 10.00 \\
Bonferroni-corrected peeking & none & 0.021 & 0.098 & 0.259 & 0.022 & 7.90 & 12.90 \\
AdaStop $N{=}2,K{=}4$ & none & 0.021 & 0.151 & 0.429 & 0.020 & 7.95 & 15.90 \\
AdaStop, one-sided variant & none & 0.043 & 0.238 & 0.567 & 0.043 & 7.95 & 15.90 \\
\midrule
Ladder, $\eta=\sigma$ & plug-in & 0.056 & 0.206 & 0.486 & 0.107 & 5.00 & 10.00 \\
Ladder, $\eta=2\sigma$ & plug-in & 0.001 & 0.008 & 0.055 & 0.029 & 5.00 & 10.00 \\
Robbins e-process, as written & plug-in & 0.038 & 0.181 & 0.487 & 0.126 & 7.90 & 12.90 \\
Robbins e-process, corrected & plug-in & 0.002 & 0.019 & 0.108 & 0.065 & 7.99 & 12.99 \\
\bottomrule
\end{tabular}
\end{table}

\paragraph{The e-process as written is not anytime-valid.} The natural
candidate-versus-incumbent gate sums $S_t=\sum_{i\le t}(x_i-\bar y_m)/\sigma$ over candidate runs against the incumbent's $m=5$-run mean, as if that mean were known. It
is not: its error is shared by every term, so the sum's variance grows as
$t+t^2/m$ rather than $t$, and the mixture under-covers more the longer the gate
runs. Its false-accept rate is 0.038 at our horizon of 8 runs,
0.149 at 32 and 0.280 at 128, and tends to $1/2$: whenever the incumbent's
mean came out low, $S_t$ drifts upward without bound. The fix runs the same mixture on the information clock
$I_t=tm/(m+t)$ with $B_t=S_t\,m/(m+t)$, under which the score is Brownian motion
and, for Gaussian scores with known $\sigma$, Ville's inequality holds at every horizon: 0.002, 0.003 and
0.004. This is the classical sequential test against a fixed control, and since $I_t<m$ its evidence is capped by the incumbent's own runs. Any test against a fixed five-run incumbent has this cap; re-drawing the incumbent, as AdaStop does, removes it.

\paragraph{The sophisticated machinery does not pay for itself.} Corrected, the
gate holds $\alpha$ with room to spare and has little power left: 0.019 at
$\Delta=0.5\sigma$ for 7.94 candidate runs. The most favourable valid
variant we tried, a one-sided mixture with scale $\tau=2$ (of
$\tau\in\{0.25, 0.5, 1, 2\}$), reaches 0.058 at false-accept 0.009. A fixed-$\lambda$ martingale on the same clock, tuned to this effect ($\lambda=1.75$), reaches 0.099 at 0.020 (worst 0.032). A fixed-$n$ Welch $t$ on five runs reaches 0.180 at 0.046: 1.8$\times$ the best of these, for fewer runs and with no external $\sigma$. This
is the known price of time-uniform validity at a short horizon, and a loop that
knows its horizon should not pay it. The gate as written has Welch's power (0.181) only because it is not valid, and the most powerful rule in the table that holds $\alpha$ on this null is AdaStop's one-sided variant (0.238), at 7.66 candidate runs plus as many re-drawn incumbent runs; on about that budget a Welch test at $k=8$ reaches 0.250 (Table~\ref{tab:runcount}). Without a futility boundary, which we did not add, the
e-process cannot stop early near $\Delta=0$: corrected, it spends at least 7.94 of its
8 candidate runs at every $\Delta\le0.5\sigma$. Up to $\Delta=0.5\sigma$ a Welch test at any $n$ outperforms the corrected gate, and at $1\sigma$ Welch needs 2 runs per arm against the gate's 7.66 (Table~\ref{tab:matched}, Appendix~\ref{app:matched}).

\paragraph{Real comparisons between arms of unequal variance.} The replay above shifts one
pool by a constant, so both arms carry the same variance. Real comparisons do not: Adam
against Muon on each task, in both directions, SD ratios from 0.53 to 1.89. The
full pools resolve the sign at one-sided 0.05 on three tasks, six of 16
directed comparisons, and we score those. Welch keeps a better candidate 0.382 of the time
at 5.00 runs. Because that truth comes from the runs being scored, we also took it from a
random half of each pool and scored on the other: Welch then reaches 0.394. The corrected
e-process, given the incumbent's $\sigma$, reaches 0.188, most of it from OBQA
(0.406), where that $\sigma$ understates the candidate's. AdaStop, which re-draws the
incumbent, reaches 0.322 in its published form and 0.450 one-sided, the most here, though the one-sided variant is no more exact than Welch: under the unequal-variance null below it averages 0.054, worst 0.076. Best-of-1 keeps a genuinely \emph{worse} candidate
20.0\% of the time (21.9\% split-half), against 0.2\% for Welch (1.2\%).

\paragraph{Welch under a true null with unequal variances.} The shift replay has equal variances by construction. For a true null with unequal
variances we centre each pool on its own mean, keeping its real spread and shape, and
test the two optimizers of each task against each other in both directions (SD ratios
0.53 to 1.89, 40{,}000 draws per pair). At $k=5$ per arm Welch's
false-accept averages 0.047, worst 0.073, with seven of 16
pairs above $\alpha$ after Bonferroni. Across all 240 ordered pairs of
conditions (ratios up to 3.7) it averages 0.049, worst 0.095, with 91 above $\alpha$ after Bonferroni.
More runs narrow the worst case slowly (Table~\ref{tab:runcount}). The excess is not the variance ratio: Gaussian arms at the largest same-task ratio give 0.048. It comes from the shape of the pools. Unbalanced arms show why Welch
rather than a pooled $t$: at 3 candidate runs against 10 incumbent runs Welch gives
0.046 (worst 0.090) and the pooled $t$ 0.058 (worst
0.125). So Welch is not exact: it overshoots $\alpha$ by up to 0.023 at $k=5$, and we read it as approximately level.

\paragraph{Scale-free anytime-valid tests pay the same price.} The e-processes above need $\sigma$. The $t$-test martingale of
\citet{wang2023anytimet} needs no scale, and neither does the betting e-process of
\citet{waudbysmith2024betting} on a bounded score. Over eight candidate and incumbent
pairs (Table~\ref{tab:unknown}) the martingale at its most powerful setting holds
$\alpha$ (0.010) and reaches 0.050 at $0.5\sigma$; on the same sixteen runs a
fixed-$n$ Welch reaches 0.250. Betting on differences bounded by $\pm1$ never reached its threshold in eight pairs. So the cost comes from time-uniform validity at a short horizon, whether or not the scale is known.

\paragraph{But $\sigma$-free is not by itself a virtue.} The parameter-free
Ladder margin needs no noise scale and is the worst rule after best-of-1
(0.251 false-accept): its guarantee is on leaderboard error, not on
accepting a null candidate, so it has no type-I guarantee at any margin.

\paragraph{A loop is a sequence of decisions.} Everything so far scores one decision.
We replayed 100 decisions against a running incumbent on each pool, 1{,}000
loops per condition (Table~\ref{tab:sequence}, Appendix~\ref{app:matched}). When no proposal
improves anything, best-of-1 reports a gain of 2.17$\sigma$ from nothing. Five-run Welch at
$\alpha=0.05$ per decision still accepts at least once in 0.53 of loops and reports
0.64$\sigma$: an accepted candidate's runs are a lucky draw, and that inflated incumbent
then blocks later accepts. Dividing $\alpha$ by 100 removes this (0.02) and nearly
stops progress. With 10\% of proposals gaining $0.5\sigma$ and 10\% losing it, that test banks
0.01$\sigma$ against plain Welch's 0.17$\sigma$. On true gain best-of-1 beats Welch, 0.60$\sigma$ in that stream and, when 40\% of proposals do harm, 0.35$\sigma$ against 0.19$\sigma$, at a fifth of the runs, while reporting 2.75$\sigma$: a lucky stale incumbent shields it from bad accepts. Once it re-measures the accepted
state on five fresh runs it loses 2.10$\sigma$ in the harmful stream, whereas
re-measured Welch gains 0.31$\sigma$. These streams are our assumptions, not
measurements. We conclude that a per-decision level does not make a loop's reported gain
trustworthy under any rule here; only runs taken after the loop stops are free of its selection.

\subsection{What does break a guarantee is a plug-in \texorpdfstring{$\sigma$}{sigma}}
\label{sec:sigma-calibration}

The rules in Table~\ref{tab:rules} divide into two kinds. Recomputing every rule with
$\sigma$ estimated from three runs instead of known, exactly four rules move
by more than two percentage points (both e-processes and the two Ladder margin
rules), and every other row stays within 0.004, at most
1.3 standard errors of the independent draws the two columns use. Those are the rules that take a noise scale as an argument. The Welch, Bonferroni and AdaStop rows do not move because they never had a $\sigma$ to get wrong: Welch and Bonferroni standardise by the runs' own sample SD with a reference distribution that pays for that estimate, and AdaStop's permutation null needs no scale. The Ladder already exceeds $\alpha$ at
$\eta=\sigma$ with $\sigma$ known (0.056) and doubles with a three-run
$\hat\sigma$ (0.107); at $\eta=2\sigma$ it moves too but stays under
$\alpha$, so a wide margin trades power rather than level.

\paragraph{This is not an argument against measuring $\sigma$.} Using
$\hat\sigma$ to \emph{size} an experiment fails visibly, in a run count the
reader can see; using it \emph{inside} the accept rule fails silently, in a
level no output reveals. We recommend the first and not the second.
Table~\ref{tab:sigma} prices the second. Under an oracle $\sigma$ the corrected gate sits
at 0.002. Reusing the incumbent's own five runs, the free option a loop
would reach for, gives 0.040; a dedicated three-run calibration gives
0.064 and inflates eleven of 16 conditions; five runs give
0.034 with three inflated, and ten is the first budget with none.
The corrected gate is conservative enough that a longer $\hat\sigma$ spends its slack
rather than the level; the gate as written has no slack, and even at twenty runs
ten conditions stay inflated. The textbook fix is to carry
$\hat\sigma$'s own uncertainty in the threshold, as the first stage of Stein's
two-stage procedure does~\citep{stein1945twostage}: a $t$ test on an independent
$k$-run $\hat\sigma$ with a $t_{k-1}$ critical value. It averages 0.037
at $k=3$, but four of 16 conditions still exceed $\alpha$
(worst 0.063, and 0.087 over all $k$) because the pools are not
normal, and its price is power: 0.128 at $0.5\sigma$ against 0.217 with $\sigma$ known. The
direction is the trap: a short $\hat\sigma$ is usually low (its median
undershoots $\sigma$), so a plug-in gate usually becomes \emph{more eager}. At $k=3$ the corrected gate's power rises from
0.019 to 0.161 along with its false-accept, and a reader
comparing only power columns would draw the opposite conclusion from the truth.

\paragraph{A resampled threshold helps only if it drops $\hat\sigma$.} Since the excess
comes from non-normal pools, a threshold calibrated by resampling should recover the
level. At $k=3$ with 8 candidate and 5 incumbent runs (Table~\ref{tab:unknown}) a
bootstrap-$t$ threshold on the same statistic does not: its worst condition is
0.096. A permutation test of the means does, with worst 0.048 and no
condition above $\alpha$, and with more power than the calibrated $t$ (0.223 against
0.129), because it needs no $\hat\sigma$ at all, and level with Welch's 0.216. That result rests on exchangeable
arms. On the unequal-variance null above, a five-run permutation test averages
0.051 with worst 0.071, level with Welch.

\begin{table}[t]
\centering
\caption{Tests that need no externally supplied $\sigma$, or that carry its error in
the threshold, $\alpha=0.05$, on the real pools under the shift null. ``Worst'' is
the worst of 16 conditions. The first three blocks spend 8 candidate and 5
incumbent runs (and 3 calibration runs in the first block); the last spends eight
pairs, sixteen runs. $c$ is the martingale's tuning constant. Every rate has Monte-Carlo SE at most 0.003 per condition; the calibrated row is a separate draw from Table~\ref{tab:sigma}.}
\label{tab:unknown}
\small
\begin{tabular}{@{}lrrr@{}}
\toprule
Test & false-acc. & worst & pw@$0.5\sigma$ \\
\midrule
Calibrated $t_{k-1}$, $k=3$ & 0.038 & 0.064 & 0.129 \\
Bootstrap-$t$ threshold, $k=3$ & 0.038 & 0.096 & 0.157 \\
\midrule
Welch $t$ & 0.053 & 0.068 & 0.216 \\
Permutation of means & 0.035 & 0.048 & 0.223 \\
Studentized permutation & 0.040 & 0.049 & 0.217 \\
\midrule
$t$-test martingale, $c=0.25$ & 0.010 & 0.017 & 0.050 \\
$t$-test martingale, $c=0.5$ & 0.007 & 0.009 & 0.042 \\
$t$-test martingale, $c=1$ & 0.003 & 0.004 & 0.027 \\
Betting e-process & 0.000 & 0.000 & 0.000 \\
\bottomrule
\end{tabular}
\end{table}

\begin{table}[t]
\centering
\caption{False-accept under a true null ($\Delta=0$) by where the noise scale
comes from, $\alpha=0.05$, mean over 16 conditions at 200,000
trials per condition and source. ``Infl.'' counts conditions above $\alpha$ by
a one-sided $z$ test, Bonferroni-corrected over the 16. The two gates are
those of Table~\ref{tab:rules}; calibrated~$t$ is a fixed-$n$ test with a $t_{k-1}$
critical value. Calibration runs are fresh draws from the pool, as in Table~\ref{tab:rules}'s
$\hat\sigma$ column, and a tied draw has $\hat\sigma$ floored at one test item; both
come from the 30 runs that define the oracle, so every row is optimistic
(Sec.~\ref{sec:floor}).}
\label{tab:sigma}
\small
\setlength{\tabcolsep}{3.5pt}
\begin{tabular}{@{}lrrrrrrrr@{}}
\toprule
& & \multicolumn{3}{c}{e-process, corrected} & \multicolumn{2}{c}{as written} & \multicolumn{2}{c}{calibrated $t$} \\
\cmidrule(lr){3-5}\cmidrule(lr){6-7}\cmidrule(lr){8-9}
Source of $\sigma$ & Extra & f.-acc. & Infl. & pw@$0.5\sigma$ & f.-acc. & Infl. & f.-acc. & Infl. \\
\midrule
oracle $\sigma$ (all $n=30$ runs) & -- & 0.002 & 0 & 0.019 & 0.038 & 0 & 0.047 & 2 \\
incumbent's own 5 runs & -- & 0.040 & 5 & 0.115 & 0.097 & 14 & 0.052 & 8 \\
calibration, 3 runs & 3 & 0.064 & 11 & 0.161 & 0.126 & 14 & 0.037 & 4 \\
calibration, 5 runs & 5 & 0.034 & 3 & 0.105 & 0.090 & 14 & 0.045 & 5 \\
calibration, 10 runs & 10 & 0.015 & 0 & 0.062 & 0.063 & 14 & 0.047 & 5 \\
calibration, 20 runs & 20 & 0.008 & 0 & 0.040 & 0.050 & 10 & 0.046 & 3 \\
\bottomrule
\end{tabular}
\end{table}

\section{The floor is not a property of the code}
\label{sec:hardware}

Sections~\ref{sec:floor} and~\ref{sec:rules} use one hardware setup. Here we
measure how much a score changes when only the GPU changes.

We evaluated fixed weights (no training, no quantization, identical model
files) in a byte-identical container, repeatedly, on 7 NVIDIA GPU models
spanning 5 compute capabilities, at 5 sites, over 3 models
from two families and 3 tasks: 3,627 evaluations in 39
(model, task, GPU) cells (Tables~\ref{tab:xhw} and~\ref{tab:xhw-long},
Appendix~\ref{app:xhw}). Note that this breadth belongs to one model: only
Llama-3.2-1B ran on all 7 cards and 5 sites, while the other
two reach three cards at one site. The result is stronger
than ``scores differ across
hardware'', which is known~\citep{hochlehnert2025sober,yuan2025nondeterminism}.

\paragraph{Nondeterminism is quantized by item.} Every accuracy value in the
archive is an exact integer multiple of $1/N$, where $N$ is that task's eval-set
size, with no exceptions out of 3,627 and a worst residual of
$9.1\times10^{-13}$ from the nearest whole count, including MMLU, whose number spans 57
subject splits, because the harness micro-averages the pooled questions. The answer is an argmax,
so it can change only where the kernels move the top two loglikelihoods by more than the gap
between them, and a score cannot move continuously. The same holds on the pipeline's own runs,
to within $9.1\times10^{-13}$. The quantum is one question: 0.042 points on ARC-Easy
($N=2376$), 0.0071 on MMLU ($N=14042$). An accuracy of \texttt{0.6359427609}
implies ten decimals the measurement does not have; 1511 of 2376 correct makes ``is this
one question or thirty?'' immediately visible.

\paragraph{Some triples are pinned and others wander.}
13 of 39 cells are \emph{pinned}: every repetition returns one
identical integer, over as many as 117 repetitions. The rest \emph{wander} over a
contiguous band, spanning at most 30 items between its extremes.
Which of the two happens is not
a property of the card: every pinned cell belongs to one of the two Blackwell-generation parts (B200 in 6 of 9, RTX PRO 6000 in 7 of 9 of their cells), and the other five cards
we ran never pin at all. That is not a site or a driver artifact: the B200, the
RTX PRO 6000 and the L4 all run at one site, on one driver, out
of the same container, and two of them pin while the third never does. The card is close to
necessary and not sufficient: the RTX PRO 6000 pinned at Llama-3.2-3B/ARC-Easy
over 77 runs wanders at Llama-3.2-3B/HellaSwag.

\paragraph{Which GPUs produce the drift?} A GPU whose logged scores repeat
exactly cannot change an answer.
That batch-dependent kernel reductions make LLM inference nondeterministic is
established~\citep{he2025defeatingnondeterminism,badash2026hawkeye,yuan2025nondeterminism};
what is open is where that enters an accuracy number and why it reaches some
(model, task, card) triples and not others. The harness scores ARC-Easy and
HellaSwag by an argmax over length-normalised loglikelihoods and MMLU over raw
ones, so an item can change answer only where the kernels move those scores by
more than the gap between its top two choices. We instrumented twenty
arms (of the 27 combinations of three models, three tasks and
three cards) at eight repetitions
each, logging every per-choice loglikelihood at every repetition
(559,357 per repetition). We then rebuilt every
item's correctness from them with no disagreement against the harness's own
metric. We expected pinned arms to have wide margins. Instead, Nine never reach margins at all, because they are bit-exact: across
254,844 loglikelihoods none differs between any two repetitions, and
each returns exactly the integer its cell pins at in the archive, so logging did
not change the computation. In the other eleven, the perturbing arms, 1.9\% to
58.5\% move, by up to 2.28 nats. A bit-exact arm cannot
change an answer by construction, so these arms add no evidence. The evidence
comes from the arms whose scores do move.

\paragraph{Batching is necessary for the drift.} These arms let vLLM schedule up to
16 sequences together, so what shares a kernel launch with an item can change
from one repetition to the next. We re-ran four perturbing arms
(Llama-3.2-1B on the L4 and Llama-3.2-3B on the B200, ARC-Easy and HellaSwag)
changing one engine argument,
\texttt{max\_num\_seqs=1}. All four became bit-exact: where
13.4\% to 38.7\% of loglikelihoods had moved, none of
99,338 now does. Bit-exact is not the same as agreeing with the batched
number: the L4 on Llama-3.2-1B/ARC-Easy now pins at 1520 items,
outside the 1512--1518 band of all 87 batched archive
runs. The price is 1.9 to 3.1$\times$ the wall-clock. We did
not log batch membership, so this does not separate varying composition from
batch-size-dependent kernel selection; it shows batched execution is necessary.

\paragraph{The same card, bit-exact on one model and not on another.} Holding
the silicon fixed, both Blackwell parts split by model. On the B200,
five arms on Llama-3.2-1B and gemma-2-2b are bit-exact across 155,506
loglikelihoods while two on Llama-3.2-3B move 14.5\%
and 25.3\%; on the RTX PRO 6000 the same model moves
1.9\% and 2.4\% and the others nothing. Same part,
site, driver, container and harness; what changes is the model, and with it the
shape of every matrix the kernels see. Determinism here is a property of the
computation, not of the part number.

The margin then decides \emph{which} items move. Call an item at risk when its margin is smaller than its arm's largest measured shift; we take the threshold from the shift rather than the flips, since the largest flipped margin would contain them by construction. Every flip fell inside that set, but the set is loose: pooled, 237 of 14,684
at-risk items flipped, a precision of 1.6\%. Of those flips,
169 (71\%) cross the correctness boundary, and
ten of the eleven perturbing arms moved their score.
The exception is the RTX PRO 6000 on Llama-3.2-3B/ARC-Easy: 2.4\% of
its loglikelihoods move and no normalised argmax changes, matching the
1694 it returns on all 77 archive runs, so bit-exactness is
sufficient for a pinned score but not necessary. MMLU adds a case margins alone
hide: each choice is one token, and in bf16 5.8\% of items tie
exactly between two choices; 96 of the 111 flips of
Llama-3.2-1B on the L4 are such ties broken the other way.

So a discrete argmax is why a score moves in whole items, and three things
decide whether it moves: whether batching perturbs the scores, whether an item's
margin lies inside that perturbation, and whether the flip crosses the
correctness boundary. Only the first is a lever a practitioner holds, at a price
in throughput. This rests
on twenty arms and four interventions: enough to establish the
chain where we measured it, not to predict which triples pin elsewhere.

\paragraph{Two cards that never vary can still disagree.} Of the
six cross-architecture pairs where both arms pin, the widest in items is
gemma-2-2b/HellaSwag: the \texttt{sm\_100} B200 pinned at
7271 items
and the \texttt{sm\_120} RTX PRO 6000 at 7291, 20 items
apart, 0.199 accuracy points, with \emph{zero} within-arm variance on
either side, over 93 and 101 repetitions. That offset is
2.3$\times$ the tightest replicate SD we measure anywhere in
Sec.~\ref{sec:floor}: two loops running the same code on two cards would
disagree about the same candidate, reproducibly.

\section{What to do instead}
\label{sec:reco}

\begin{enumerate}\itemsep0pt\parskip0pt\topsep2pt
\item \textbf{Measure the floor before trusting any comparison, with at least ten runs.}
  A five-run SD is a draw: 6 of our 16 fall outside the bootstrap interval of the
  $n=30$ estimate, and ten runs are the first budget at which a plug-in did not inflate the
  corrected gate. A five-run test is a different thing, since its threshold carries that uncertainty.
\item \textbf{Decide with a test that carries its own variance estimate, Welch or a permutation test,
  and choose $k$ from the effect you must detect.} A Welch $t$ on $k=5$ had 1.8$\times$
  the power of the best valid e-process we tried (0.180 against 0.099 at $\Delta=0.5\sigma$), at false-accept 0.046 against 0.020. Five runs find a
  one-$\sigma$ gain 42\% of the time and thirty find it 99\% of the time
  (Table~\ref{tab:runcount}); the effect chased here, $\rho=0.20$, would need about 290 runs
  per arm for 80\% power. An e-process against a sampled incumbent must run on the information clock.
\item \textbf{If you must plug in a $\sigma$, pay for its error in the threshold, or
  drop it.} Three runs take the corrected gate from 0.002 to 0.064;
  a $t_{k-1}$ critical value keeps the average near $\alpha$ at a cost in power, and a
  permutation test of the means needs no $\hat\sigma$ at all (Table~\ref{tab:unknown}).
\item \textbf{Report a loop's gain only from runs taken after it stops.} Every rule we replayed
  overstates its gain from inside the loop; runs taken after it stops are free of the loop's selection.
\item \textbf{State the hardware, and report items.} The same weights can score
  differently on another GPU, and ten decimals of accuracy is a claim the measurement
  cannot support; 1511 of 2376 can be checked.
\end{enumerate}

\begin{table}[t]
\centering
\caption{One-sided Welch $t$ by runs per arm, $\alpha=0.05$. False-accept is the
exact unequal-variance null of Sec.~\ref{sec:rules} over the 16 same-task
pairs; power, a separate draw from Table~\ref{tab:rules}, is on the same pools shifted by $\Delta$ in units of the condition's own
SD.}
\label{tab:runcount}
\small
\begin{tabular}{@{}rrrrr@{}}
\toprule
$k$ per arm & false-acc. & worst pair & pw@$0.5\sigma$ & pw@$1\sigma$ \\
\midrule
3 & 0.041 & 0.074 & 0.109 & 0.236 \\
5 & 0.047 & 0.073 & 0.179 & 0.423 \\
8 & 0.049 & 0.069 & 0.250 & 0.611 \\
10 & 0.050 & 0.068 & 0.295 & 0.704 \\
15 & 0.050 & 0.070 & 0.390 & 0.855 \\
20 & 0.051 & 0.067 & 0.476 & 0.934 \\
30 & 0.050 & 0.064 & 0.619 & 0.987 \\
\bottomrule
\end{tabular}
\end{table}

\section{Limitations}
\label{sec:limits}

The floor is measured on \emph{one} pipeline; a second family, Gemma-2, has a wider
one (Appendix~\ref{app:gemma}), and on the community anchor loop it depends on the card and what shares it (Appendix~\ref{app:autoresearch}), so what transfers is the method, not the number. Neither a multi-seed noise floor nor a
loss-to-downstream decoupling is new \citep{zhao2026transformermods}; the floor
of this kind of pipeline, and its ratio to the effect chased, is. Freezing data
synthesis makes our $\sigma$ an underestimate. The
survey establishes what is \emph{coded}, not how often an agent follows a rule stated
only in its prompt. The replays resample real pools, and the sequence replay's proposal streams are assumed. The localisation does not
predict which triples pin elsewhere, while the batch-size intervention covers
four arms on two cards. The replay treats $\sigma$ as fixed for a campaign,
but it moved up to 1.89-fold within one task when only the optimizer
changed, so a loop whose edits change the pipeline must re-measure it. Reporting
items applies to count-based metrics; a continuous or sampled metric has no
lattice.

\section{Conclusion}
\label{sec:conclusion}

An autonomous research loop is a measuring instrument that acts on its own
readings, and no one would trust an instrument whose noise had never been
measured. For the pipeline we re-ran, the noise was larger than the effect being
chased, varied 3.7-fold between settings, and changed
with the GPU the evaluation ran on. Against that measured noise, a five-run Welch or permutation test did better at this horizon than the anytime-valid gates. However, no per-decision rule made a loop's reported gain trustworthy, and the reliable way to break a guarantee
was to hand a rule a noise scale estimated from too few runs. Therefore, before tuning the
accept rule, re-run the unchanged pipeline on the machine the loop will use, and
let the test carry its own estimate of the noise. We expect the same wherever a
single number gates a decision: safety evaluations, leaderboard submissions, and
the regression checks that decide whether a model ships.

\section*{Acknowledgements}

This work was supported by the DEVCOM Army Research Laboratory under Cooperative
Agreement No.~W911NF2420176.

\section*{AI use statement}

The authors used an AI coding assistant for software engineering and analysis
support: writing and debugging the replication, harvesting and analysis scripts,
porting estimators between them, drafting and revising text, and operating the
build that generates this manuscript. Every experimental result reported here
comes from executing the pipeline and the evaluation harness on real hardware;
no result, table entry, figure or citation was produced by a language model. The authors read every primary source cited in the survey of
Sec.~\ref{sec:survey} themselves, at the commit or in the full text, and take
full responsibility for the entire contents of this paper, including any part
drafted with AI assistance.

\section*{Reproducibility statement}

The manuscript is generated: a single script reads the committed run-level CSVs,
the result JSON archive and the analysis outputs, computes every number in the
text, the tables and the figure, and emits the \LaTeX{} source. The replication
CSVs (480 runs, with the validation loss of each), the
cross-hardware result archive (3,799 JSON files: the 3,627 counted
here and 172 from the instrumented and ROCm arms, each arm with a
provenance file recording GPU model, driver and container digest), the per-arm
outputs of the loglikelihood analysis, the accept-rule replays, the scripts behind every analysis
output, and the survey's per-system evidence at full commit hashes are available from the authors. The per-sample loglikelihood logs behind
Sec.~\ref{sec:hardware} (559,357 values per repetition, several
gigabytes) are available from the authors on request. The
generator asserts, at build time, that the paired evaluations agree with the
replication CSV on every run, that the survey tables agree with the survey
document's own counts, and that every accuracy in the cross-hardware archive is
an exact multiple of $1/N$. The build fails rather than emitting a number if any
of these drift.

\bibliography{refs}
\bibliographystyle{iclr2027_conference}

\FloatBarrier
\appendix
\FloatBarrier
\section{Per-condition noise floor at \texorpdfstring{$n=30$}{n=30}}
\label{app:floor}

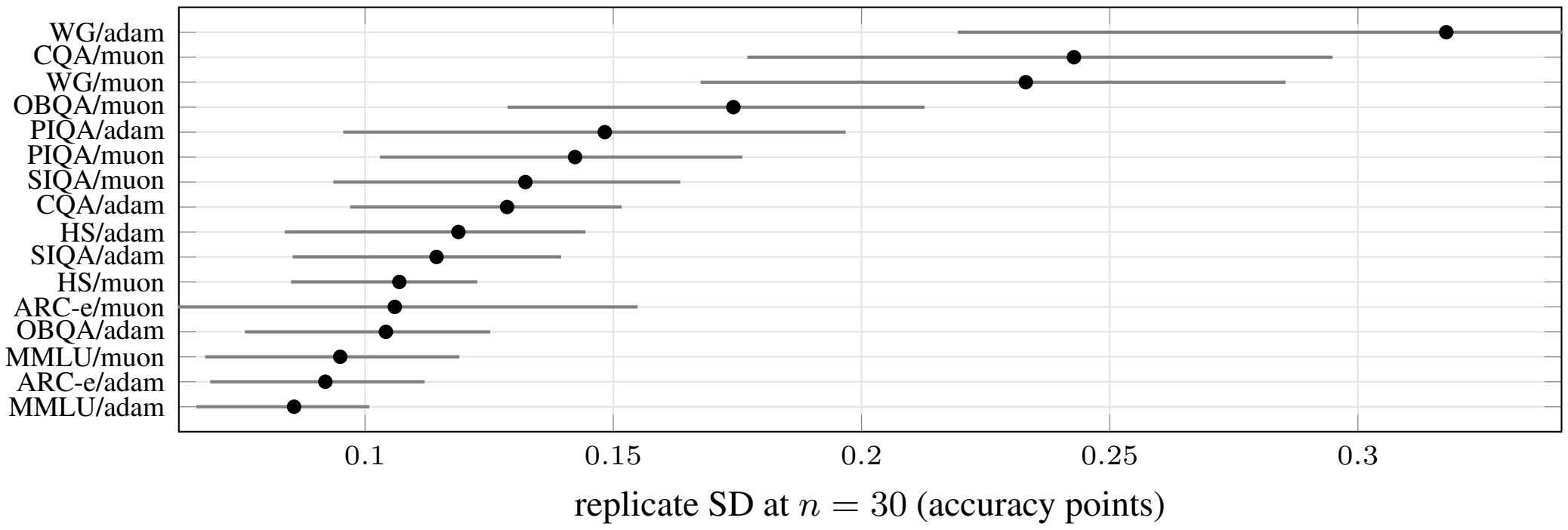
\begin{figure}[t]
\centering
\begin{tikzpicture}
\begin{axis}[
  width=0.98\linewidth, height=5.3cm,
  xlabel={replicate SD at $n=30$ (accuracy points)},
  ytick={0,1,2,3,4,5,6,7,8,9,10,11,12,13,14,15}, yticklabels={MMLU/adam,ARC-e/adam,MMLU/muon,OBQA/adam,ARC-e/muon,HS/muon,SIQA/adam,HS/adam,CQA/adam,SIQA/muon,PIQA/muon,PIQA/adam,OBQA/muon,WG/muon,CQA/muon,WG/adam},
  y tick label style={font=\scriptsize}, x tick label style={font=\scriptsize},
  xlabel style={font=\small},
  xtick={0.1,0.15,0.2,0.25,0.3,0.35,0.4}, xticklabel style={/pgf/number format/fixed, /pgf/number format/precision=2},
  scaled x ticks=false,
  ymin=-1, ymax=16, grid=major, grid style={gray!20},
]
\draw[thick,gray] (axis cs:0.0660,0) -- (axis cs:0.1009,0);
\draw[thick,gray] (axis cs:0.0688,1) -- (axis cs:0.1120,1);
\draw[thick,gray] (axis cs:0.0678,2) -- (axis cs:0.1190,2);
\draw[thick,gray] (axis cs:0.0758,3) -- (axis cs:0.1252,3);
\draw[thick,gray] (axis cs:0.0534,4) -- (axis cs:0.1549,4);
\draw[thick,gray] (axis cs:0.0851,5) -- (axis cs:0.1226,5);
\draw[thick,gray] (axis cs:0.0854,6) -- (axis cs:0.1395,6);
\draw[thick,gray] (axis cs:0.0838,7) -- (axis cs:0.1444,7);
\draw[thick,gray] (axis cs:0.0970,8) -- (axis cs:0.1517,8);
\draw[thick,gray] (axis cs:0.0936,9) -- (axis cs:0.1635,9);
\draw[thick,gray] (axis cs:0.1030,10) -- (axis cs:0.1760,10);
\draw[thick,gray] (axis cs:0.0956,11) -- (axis cs:0.1968,11);
\draw[thick,gray] (axis cs:0.1287,12) -- (axis cs:0.2127,12);
\draw[thick,gray] (axis cs:0.1676,13) -- (axis cs:0.2854,13);
\draw[thick,gray] (axis cs:0.1770,14) -- (axis cs:0.2949,14);
\draw[thick,gray] (axis cs:0.2194,15) -- (axis cs:0.3947,15);
\addplot[only marks, mark=*, mark size=1.6pt, black] coordinates {(0.0857,0) (0.0920,1) (0.0950,2) (0.1042,3) (0.1060,4) (0.1069,5) (0.1144,6) (0.1188,7) (0.1286,8) (0.1323,9) (0.1423,10) (0.1483,11) (0.1742,12) (0.2331,13) (0.2428,14) (0.3178,15)};
\end{axis}
\end{tikzpicture}
\caption{The measured floor before quantization, all 16 conditions, with
bootstrap 95\% CIs on the SD. Spurious gains come from the difference of two
runs, whose SD is $\sqrt2\sigma$.}
\label{fig:floor}
\end{figure}

\begin{table}[h]
\centering
\caption{Every condition at $n=30$, tightest to noisiest, in accuracy points,
with 10{,}000-sample bootstrap 95\% CIs on the SD (same estimator, $B$ and seed
as Figure~\ref{fig:floor}).}
\small
\begin{tabular}{@{}lrrrl@{}}
\toprule
Condition & $n$ & Mean & SD & 95\% CI on SD \\
\midrule
MMLU/adam & 30 & 62.36 & 0.086 & $[0.066,\,0.101]$ \\
ARC-e/adam & 30 & 71.04 & 0.092 & $[0.069,\,0.112]$ \\
MMLU/muon & 30 & 62.34 & 0.095 & $[0.068,\,0.119]$ \\
OBQA/adam & 30 & 39.05 & 0.104 & $[0.076,\,0.125]$ \\
ARC-e/muon & 30 & 71.08 & 0.106 & $[0.053,\,0.155]$ \\
HS/muon & 30 & 71.57 & 0.107 & $[0.085,\,0.123]$ \\
SIQA/adam & 30 & 47.20 & 0.114 & $[0.085,\,0.139]$ \\
HS/adam & 30 & 71.44 & 0.119 & $[0.084,\,0.144]$ \\
CQA/adam & 30 & 73.83 & 0.129 & $[0.097,\,0.152]$ \\
SIQA/muon & 30 & 47.19 & 0.132 & $[0.094,\,0.163]$ \\
PIQA/muon & 30 & 76.97 & 0.142 & $[0.103,\,0.176]$ \\
PIQA/adam & 30 & 77.03 & 0.148 & $[0.096,\,0.197]$ \\
OBQA/muon & 30 & 39.20 & 0.174 & $[0.129,\,0.213]$ \\
WG/muon & 30 & 68.56 & 0.233 & $[0.168,\,0.285]$ \\
CQA/muon & 30 & 73.78 & 0.243 & $[0.177,\,0.295]$ \\
WG/adam & 30 & 68.52 & 0.318 & $[0.219,\,0.395]$ \\
\bottomrule
\end{tabular}
\end{table}

\FloatBarrier
\section{A second model family: Gemma-2}
\label{app:gemma}

We expected the floor to be a property of the pipeline rather than of Llama, so we
ran the corrected pipeline again with a Gemma-2 2B student (\texttt{gemma-2-2b-it})
distilled from a Gemma-2 9B teacher, 30 times in each of the same 16
settings: 480 runs, every one with both a full-precision and a GPTQ score.
Four things differ from the Llama runs. The teacher is 9B, because the teacher must
share the student's tokenizer. The training text is the same frozen synthetic set,
which Llama generated, reused as text. Scores come from the Hugging Face backend of
lm-eval rather than vLLM, which cannot represent a Gemma-2 model whose output layer
was trained apart from its input embedding. For MMLU the search ranked trials with a
validation batch of 32 rather than 128, because 128 ran out of memory with Gemma's
256k-token vocabulary; this changes how trials are ranked, not training or the
reported score. We therefore compare spreads, not score levels.

Before quantization the floor is wider on Gemma. The median SD across conditions is
0.22 points against 0.12 for Llama, and it runs from 0.07
(MMLU/adam) to 0.45 (OBQA/muon). After GPTQ the two families are close,
with a median SD of 0.52 points against 0.55. The optimizer effect on the
quantization gap, in units of its own noise, is $\rho=0.20$ on Gemma and
0.20 on Llama, so testing it needs about 300 runs per arm on Gemma and
290 on Llama. We read this as the floor travelling with the pipeline: its size
depends on the model, and the ratio that decides how many runs a comparison needs
does not move. Table~\ref{tab:gemma} lists every condition.

\begin{table}[!ht]
\centering
\caption{Gemma-2 at $n=30$ per condition, tightest to noisiest, in accuracy points,
with 10{,}000-sample bootstrap 95\% CIs on the full-precision SD (same estimator as
Appendix~\ref{app:floor}). The last column is the Llama SD for the same condition.
Means are not comparable across families (different evaluation backend).}
\label{tab:gemma}
\small
\begin{tabular}{@{}lrrlrr@{}}
\toprule
Condition & Mean & SD & 95\% CI on SD & GPTQ SD & Llama SD \\
\midrule
MMLU/adam & 56.99 & 0.065 & $[0.052,\,0.075]$ & 0.148 & 0.086 \\
MMLU/muon & 56.93 & 0.108 & $[0.066,\,0.140]$ & 0.189 & 0.095 \\
HS/adam & 72.21 & 0.112 & $[0.085,\,0.133]$ & 0.206 & 0.119 \\
PIQA/adam & 79.25 & 0.149 & $[0.114,\,0.177]$ & 0.328 & 0.148 \\
PIQA/muon & 79.40 & 0.160 & $[0.119,\,0.189]$ & 0.282 & 0.142 \\
CQA/adam & 70.36 & 0.193 & $[0.138,\,0.239]$ & 0.613 & 0.129 \\
CQA/muon & 70.47 & 0.204 & $[0.139,\,0.254]$ & 0.552 & 0.243 \\
SIQA/muon & 49.97 & 0.211 & $[0.154,\,0.257]$ & 1.126 & 0.132 \\
WG/adam & 69.76 & 0.229 & $[0.179,\,0.269]$ & 0.756 & 0.318 \\
ARC-e/muon & 78.13 & 0.241 & $[0.146,\,0.311]$ & 0.523 & 0.106 \\
HS/muon & 72.09 & 0.254 & $[0.167,\,0.323]$ & 0.294 & 0.107 \\
ARC-e/adam & 77.53 & 0.283 & $[0.228,\,0.318]$ & 0.527 & 0.092 \\
WG/muon & 69.72 & 0.299 & $[0.240,\,0.344]$ & 0.546 & 0.233 \\
SIQA/adam & 50.23 & 0.303 & $[0.225,\,0.364]$ & 0.928 & 0.114 \\
OBQA/adam & 43.67 & 0.312 & $[0.233,\,0.374]$ & 0.717 & 0.104 \\
OBQA/muon & 43.89 & 0.448 & $[0.256,\,0.603]$ & 0.489 & 0.174 \\
\bottomrule
\end{tabular}
\end{table}

\FloatBarrier
\section{A second pipeline: the community anchor loop}
\label{app:autoresearch}

The survey's community anchor~\citep{karpathy2026autoresearch} trains a small
GPT for a fixed five minutes and keeps an edit when validation bits per byte
(val\_bpb) is lower. We asked how far apart two runs of the same code land. We
ran the unchanged code (commit \texttt{228791fb}) 30 times in sequence on one
NVIDIA A40. Its seed is fixed and its data order is fixed, and every run took the
same 179 steps, so the spread comes from the GPU alone. The only setting we
changed was the PyTorch allocator (\texttt{expandable\_segments}), without which the
48\,GB card ran out of memory.

The SD across runs is 0.00016 bpb. Two runs of identical code differ by up to
0.0004 at the 95th percentile of all pairs, so the keep-if-lower rule accepts an
edit that changes nothing in 50\% of comparisons. The loop's own instructions
use 0.001 bpb as the example of a gain worth weighing, which is 6 SDs of
this floor, so on one card whose throughput holds steady, one run separates gains of
that size. There the floor binds below about 0.0004, and on the edits the instructions
tell the agent to keep at ``an improvement of $\sim$0''.

That holds only while the card stays the same. We ran the same code on two more A40s
(60 runs in all). Because the budget is wall clock, a faster card fits more steps:
card 1 ran 179 steps, card 2 ran 175--179, and card 3 ran 181--182. Card 3 landed
0.0020 bpb below card 1 with the code unchanged, more than the 0.001 the
instructions name as a gain worth weighing, and the card means span 0.0031. On card
2, one run fell to 175 steps and landed 0.0056 worse than that card's
median. Across all runs, step count and val\_bpb correlate at $r=-0.95$. A loop that
compares an edit with an incumbent measured on another card, or through a dip in
throughput, therefore sees differences as large as the gains it is told to keep. We read
this as throughput, not arithmetic, setting most of this loop's floor once the card can
change. The A40
fits fewer steps into the five minutes than the H100 the loop targets, so the level of
val\_bpb is not comparable with an H100's.

We then ran the same code 60 times on the hardware the loop targets, one node of four
NVIDIA H100-SXM5-80GB. Card 0 ran 30 times in sequence. For its first 10 runs the other
three cards ran the same code at the same time; for its last 20 it had the node to
itself. While the node was shared, every card fit 888--901 steps into the five minutes;
alone, card 0 fit 948--950. Within each condition the SD is 0.0001 to 0.0003 bpb, and
among the 20 runs alone the keep-if-lower rule still accepts a null edit in
49\% of comparisons. Between the two conditions, the same card running the same code
landed 0.0037 bpb apart (0.9991 shared, 0.9954 alone), 3.7 times the 0.001
gain the instructions name. Step count and val\_bpb correlate at $r=-0.999$. In other words, on the H100,
as on the A40, the floor is small while throughput holds and as large as the gains the loop
keeps once something else on the machine takes a share of it.

\FloatBarrier
\section{Per-condition proxy correlation at \texorpdfstring{$n=30$}{n=30}}
\label{app:proxy}

The pipeline's search minimises a validation loss and the paper reports benchmark
accuracy, so the search is only as good as the agreement between the two. If the
proxy worked, lower loss would go with higher accuracy and the within-condition
correlation would be \emph{negative}. Pooling the 480 runs after
standardising both quantities inside each condition, it is $r=+0.075$
(stratified permutation $p=0.1061$, $B=20{,}000$). With tasks as the unit, since a task's Adam and Muon correlations move together, the 95\% bootstrap interval is $[-0.20,\,+0.33]$ and the sign-flip $p=0.65$. 8 of 16 conditions carry the wrong sign,
5 of them significantly, against 2 significantly in the
right direction (Table~\ref{tab:proxy}): the search's objective neither reliably
predicts nor reliably opposes the reported score.

\begin{table}[h]
\centering
\caption{Within-condition Pearson correlation between the search's own objective
(best validation loss) and the reported accuracy, at $n=30$. The search
minimises the objective, so a working proxy gives $r<0$. Pooled, $r=+0.075$
(stratified permutation $p=0.1061$).}
\label{tab:proxy}
\small
\begin{tabular}{@{}lrrr@{}}
\toprule
Condition & $n$ & $r$ & $p$ \\
\midrule
ARC-e/adam & 30 & $+0.588$ & 0.001 \\
ARC-e/muon & 30 & $+0.340$ & 0.066 \\
CQA/adam & 30 & $-0.158$ & 0.405 \\
CQA/muon & 30 & $-0.056$ & 0.768 \\
HS/adam & 30 & $+0.776$ & $<$0.001 \\
HS/muon & 30 & $+0.467$ & 0.009 \\
MMLU/adam & 30 & $-0.644$ & $<$0.001 \\
MMLU/muon & 30 & $-0.644$ & $<$0.001 \\
OBQA/adam & 30 & $+0.137$ & 0.471 \\
OBQA/muon & 30 & $+0.367$ & 0.046 \\
PIQA/adam & 30 & $-0.151$ & 0.426 \\
PIQA/muon & 30 & $+0.137$ & 0.471 \\
SIQA/adam & 30 & $-0.249$ & 0.184 \\
SIQA/muon & 30 & $-0.242$ & 0.197 \\
WG/adam & 30 & $-0.069$ & 0.715 \\
WG/muon & 30 & $+0.604$ & $<$0.001 \\
\bottomrule
\end{tabular}
\end{table}

\FloatBarrier
\section{Accept-rule survey: per-system evidence}
\label{app:accept-rules}

Table~\ref{tab:evidence} is the audit trail behind every verdict in
Sec.~\ref{sec:survey} and Tables~\ref{tab:accept-rules-main},
\ref{tab:accept-rules-appendix-loops} and~\ref{tab:accept-rules-appendix-bench}:
for each of the 26 surveyed systems, the exact artifact we read and
the exact lines the accept rule was determined from. 19 of the
26 were read from code at a pinned commit, giving 76 file and
line references; for the remaining 7 no code was inspected, and the
rule was read from the method section of the identified preprint. Commit hashes
are abbreviated to ten characters here and given in full in the survey
document released with this paper. No verdict rests on a search snippet or on a
model's description of a repository; where a \texttt{README} appears below it is
quoted at a line number, as the project's own statement about its behaviour.

\newpage
{\footnotesize
\setlength{\tabcolsep}{4pt}
\begin{longtable}{@{}>{\raggedright\arraybackslash}p{0.205\linewidth}>{\raggedright\arraybackslash}p{0.175\linewidth}>{\raggedright\arraybackslash}p{0.545\linewidth}@{}}
\caption{Per-system evidence for the accept-rule survey. ``Source of record''
is the commit inspected (with its commit date) or, where no code is
published, the preprint read in full. ``Evidence'' lists the file and line
references the verdict rests on.}
\label{tab:evidence}\\
\toprule
System & Source of record & Evidence \\
\midrule
\endfirsthead
\multicolumn{3}{@{}l}{\emph{Table~\ref{tab:evidence}, continued}}\\
\toprule
System & Source of record & Evidence \\
\midrule
\endhead
\bottomrule
\endfoot
karpathy/\allowbreak{}autoresearch & \texttt{228791fb49}, 2026-03-25 & \texttt{program.md:\allowbreak{}103-\allowbreak{}104}, \texttt{program.md:\allowbreak{}99}, \texttt{program.md:\allowbreak{}77}, \texttt{train.py:\allowbreak{}458-\allowbreak{}459}, \texttt{train.py:\allowbreak{}337} \\
trevin-\allowbreak{}creator/\allowbreak{}autoresearch-\allowbreak{}mlx & \texttt{766a25ff22}, 2026-07-02 & \texttt{rigor.py:\allowbreak{}120-\allowbreak{}122}, \texttt{rigor.py:\allowbreak{}79-\allowbreak{}88}, \texttt{rigor.py:\allowbreak{}134-\allowbreak{}135}, \texttt{rigor.py:\allowbreak{}110-\allowbreak{}113} \\
drivelineresearch/\allowbreak{}autoresearch-\allowbreak{}claude-\allowbreak{}code & \texttt{e05758fa8c}, 2026-09-07 & \texttt{README.md:\allowbreak{}11}, \texttt{skills/\allowbreak{}autoresearch/\allowbreak{}SKILL.md:\allowbreak{}64-\allowbreak{}67}, \texttt{skills/\allowbreak{}autoresearch/\allowbreak{}SKILL.md:\allowbreak{}123-\allowbreak{}125}, \texttt{skills/\allowbreak{}autoresearch/\allowbreak{}references/\allowbreak{}state.md:\allowbreak{}27}, \texttt{SKILL.md:\allowbreak{}130-\allowbreak{}131}, \texttt{SKILL.md:\allowbreak{}132-\allowbreak{}133} \\
davebcn87/\allowbreak{}pi-\allowbreak{}autoresearch & \texttt{939ede8220}, 2026-09-10 & \texttt{README.md:\allowbreak{}11}, \texttt{skills/\allowbreak{}autoresearch-\allowbreak{}create/\allowbreak{}SKILL.md:\allowbreak{}141}, \texttt{extensions/\allowbreak{}pi-\allowbreak{}autoresearch/\allowbreak{}index.ts:\allowbreak{}426-\allowbreak{}456}, \texttt{index.ts:\allowbreak{}808-\allowbreak{}811}, \texttt{jsonl.ts:\allowbreak{}29,124}, \texttt{index.ts:\allowbreak{}2364-\allowbreak{}2371}, \texttt{README.md:\allowbreak{}280} \\
AIDE /\allowbreak{} aideml & \texttt{60b3978ddf}, 2026-09-03 & \texttt{aide/\allowbreak{}journal.py:\allowbreak{}216-\allowbreak{}227}, \texttt{aide/\allowbreak{}utils/\allowbreak{}metric.py:\allowbreak{}48-\allowbreak{}49}, \texttt{aide/\allowbreak{}agent.py:\allowbreak{}190-\allowbreak{}193}, \texttt{aide/\allowbreak{}agent.py:\allowbreak{}391-\allowbreak{}394}, \texttt{aide/\allowbreak{}agent.py:\allowbreak{}237-\allowbreak{}240}, \texttt{aide/\allowbreak{}utils/\allowbreak{}config.yaml:\allowbreak{}38}, \texttt{aide/\allowbreak{}agent.py:\allowbreak{}413-\allowbreak{}435} \\
AI-\allowbreak{}Scientist v1 (Sakana), arXiv:2408.06292 & \texttt{1de1dbc1f4}, 2025-12-19 & \texttt{ai\_scientist/\allowbreak{}perform\_experiments.py:\allowbreak{}66-\allowbreak{}78} \\
AI-\allowbreak{}Scientist-\allowbreak{}v2 (Sakana), arXiv:2504.08066 & \texttt{96bd51617c}, 2025-12-19 & \texttt{ai\_scientist/\allowbreak{}treesearch/\allowbreak{}journal.py:\allowbreak{}420-\allowbreak{}502}, \texttt{journal.py:\allowbreak{}444-\allowbreak{}445}, \texttt{journal.py:\allowbreak{}430}, \texttt{journal.py:\allowbreak{}496-\allowbreak{}497} \\
MLAgentBench & \texttt{5d71205cc2} & \texttt{agent\_research.py:\allowbreak{}39-\allowbreak{}40}, \texttt{high\_level\_actions.py:\allowbreak{}78,117}, \texttt{high\_level\_actions.py:\allowbreak{}237}, \texttt{benchmarks/\allowbreak{}feedback/\allowbreak{}env/\allowbreak{}train.py:\allowbreak{}9-\allowbreak{}13} \\
MLE-\allowbreak{}STAR (Google), arXiv:2506.15692 & \texttt{63bfb33c4d} & \texttt{sub\_agents/\allowbreak{}refinement/\allowbreak{}agent.py:\allowbreak{}48-\allowbreak{}84}, \texttt{shared\_libraries/\allowbreak{}config.py:\allowbreak{}35}, \texttt{config.py:\allowbreak{}24}, \texttt{sub\_agents/\allowbreak{}initialization/\allowbreak{}agent.py:\allowbreak{}279} \\
R\&D-\allowbreak{}Agent (Microsoft) & \texttt{4834df2b6f}, 2026-09-15 & \texttt{rdagent/\allowbreak{}core/\allowbreak{}proposal.py:\allowbreak{}182,316}, \texttt{scenarios/\allowbreak{}data\_science/\allowbreak{}dev/\allowbreak{}runner/\allowbreak{}\_\_init\_\_.py:\allowbreak{}207-\allowbreak{}217}, \texttt{app/\allowbreak{}data\_science/\allowbreak{}conf.py:\allowbreak{}193}, \texttt{proposal/\allowbreak{}exp\_gen/\allowbreak{}prompts\_v2.yaml:\allowbreak{}724-\allowbreak{}726} \\
ML-\allowbreak{}Master & \texttt{6a7bf55007}, 2026-03-30 & \texttt{search/\allowbreak{}node.py:\allowbreak{}2}, \texttt{search/\allowbreak{}journal.py:\allowbreak{}60-\allowbreak{}68}, \texttt{search/\allowbreak{}mcts\_node.py:\allowbreak{}37-\allowbreak{}55}, \texttt{agent/\allowbreak{}mcts\_agent.py:\allowbreak{}790-\allowbreak{}806}, \texttt{agent/\allowbreak{}mcts\_agent.py:\allowbreak{}845} \\
Agent Laboratory & \texttt{d9017d90e3}, 2025-08-20 & \texttt{mlesolver.py:\allowbreak{}295-\allowbreak{}316}, \texttt{mlesolver.py:\allowbreak{}213,215} \\
AIRA-\allowbreak{}dojo (Meta /\allowbreak{} FAIR) & \texttt{c795d8649d}, 2025-09-26 & \texttt{src/\allowbreak{}dojo/\allowbreak{}core/\allowbreak{}solvers/\allowbreak{}utils/\allowbreak{}journal.py:\allowbreak{}241-\allowbreak{}245}, \texttt{src/\allowbreak{}dojo/\allowbreak{}core/\allowbreak{}solvers/\allowbreak{}utils/\allowbreak{}metric.py:\allowbreak{}50}, \texttt{src/\allowbreak{}dojo/\allowbreak{}solvers/\allowbreak{}mcts/\allowbreak{}mcts.py:\allowbreak{}76}, \texttt{src/\allowbreak{}dojo/\allowbreak{}analysis\_utils/\allowbreak{}meta\_data\_wrangling.py:\allowbreak{}1699}, \texttt{src/\allowbreak{}dojo/\allowbreak{}utils/\allowbreak{}logger.py:\allowbreak{}354} \\
Darwin Gödel Machine & \texttt{a565fd2d1d}, 2025-08-13 & \texttt{DGM\_outer.py:\allowbreak{}178-\allowbreak{}185}, \texttt{DGM\_outer.py:\allowbreak{}234}, \texttt{DGM\_outer.py:\allowbreak{}238}, \texttt{DGM\_outer.py:\allowbreak{}232} \\
OpenEvolve & \texttt{411fb59c88}, 2026-07-18 & \texttt{openevolve/\allowbreak{}database.py:\allowbreak{}1139}, \texttt{openevolve/\allowbreak{}config.py:\allowbreak{}385}, \texttt{config.py:\allowbreak{}389} \\
AlphaEvolve (Google DeepMind), arXiv:2506.13131 & arXiv:2506.13131 & \emph{no code inspected; read from the method section} \\
Curie, arXiv:2502.16069 & \texttt{db1b1f5615}, 2025-09-28 & \texttt{curie/\allowbreak{}nodes/\allowbreak{}exec\_validator.py:\allowbreak{}59}, \texttt{exec\_validator.py:\allowbreak{}79} \\
Wu \& Hsieh, "Closing the Auto-\allowbreak{}Research Loop: An AI Co-\allowbreak{}Scientist for Production Search Ranking", arXiv:2603.22376 & arXiv:2603.22376 & \emph{no code inspected; read from the method section} \\
MLE-\allowbreak{}bench (OpenAI) & \texttt{507f92e113}, 2026-04-24 & \emph{read at the stated commit; references in the survey document} \\
METR RE-\allowbreak{}Bench & \texttt{93b98062e5}, 2025-01-30 & \texttt{metr/\allowbreak{}task\_protected\_scoring/\allowbreak{}scoring.py:\allowbreak{}69-\allowbreak{}73}, \texttt{ai\_rd\_triton\_cumsum.py:\allowbreak{}48}, \texttt{ai\_rd\_triton\_cumsum/\allowbreak{}assets/\allowbreak{}score.py:\allowbreak{}29} \\
PaperBench (OpenAI) & \texttt{51052cede8}, 2026-04-21 & \texttt{paperbench/\allowbreak{}judge/\allowbreak{}graded\_task\_node.py:\allowbreak{}145-\allowbreak{}153}, \texttt{simple.py:\allowbreak{}679}, \texttt{paperbench/\allowbreak{}reproduce.py:\allowbreak{}56}, \texttt{reproduce.py:\allowbreak{}325-\allowbreak{}330}, \texttt{paperbench/\allowbreak{}metrics.py:\allowbreak{}97-\allowbreak{}99}, \texttt{metrics.py:\allowbreak{}140} \\
Jain \& Linares, arXiv:2606.20394 & arXiv:2606.20394 & \emph{no code inspected; read from the method section} \\
Roth et al. (NVIDIA), arXiv:2607.01366 & arXiv:2607.01366 & \emph{no code inspected; read from the method section} \\
PACE, arXiv:2606.08106 & arXiv:2606.08106 & \emph{no code inspected; read from the method section} \\
Sengupta, arXiv:2607.00871 & arXiv:2607.00871 & \emph{no code inspected; read from the method section} \\
POPPER (Huang, Jin, Li, Li, Candès, Leskovec), arXiv:2502.09858, ICML 2025 & arXiv:2502.09858 & \emph{no code inspected; read from the method section} \\
\end{longtable}
}

\providecommand{\yes}{\ensuremath{\checkmark}}   
\providecommand{\no}{--}
\providecommand{\adv}{\ensuremath{\circ}}

\begin{table}[t]
\centering
\caption{How autonomous research loops decide to keep a candidate change.
Every rule was read from primary source (repository at the stated commit, or
the paper's method section) on 2026-09-16/17; per-system file and line evidence
is in Table~\ref{tab:evidence}. \emph{k} is runs per candidate
\emph{before} the accept decision. \emph{Var.} marks whether run-to-run
variability enters the accept decision, by an estimate or by construction;
\adv{} marks a variance estimate that is computed but never reaches it.
\emph{Enf.} distinguishes a rule enforced by code from one stated in a prompt
file the agent is asked to follow; ``paper'' means the rule was read from a
method section and no code was inspected. The last row is the only surveyed
accept rule that estimates its noise scale from replicates, at 20 runs of
overhead.}
\label{tab:accept-rules-main}
\footnotesize
\setlength{\tabcolsep}{4pt}
\begin{tabular}{@{}llcccl@{}}
\toprule
System & Accept rule & $k$ & Var. & Mult. & Enf. \\
\midrule
\multicolumn{6}{@{}l}{\emph{Community autoresearch loops}}\\
\texttt{karpathy/autoresearch}    & \texttt{val\_bpb} lower $\Rightarrow$ keep; else reset & 1 & \no & \no & prompt \\
\texttt{autoresearch-mlx}         & bootstrap $P(\mathrm{better})\ge 0.95$, unused$^{a}$ & 1 & \adv & \no & prompt \\
\texttt{autoresearch-claude-code} & gain $>$ stated \texttt{noiseFloor}    & 1 & \no  & \no & prompt \\
\addlinespace
\multicolumn{6}{@{}l}{\emph{Research agents}}\\
AI-Scientist (v1)      & LLM reads means; no rule                  & 3 & \adv & \no & prompt \\
AIDE                   & greedy $\arg\max$ scalar metric           & 1 & \no & \no & code \\
Darwin G\"odel Machine & $\ge$ incumbent $-\,0.1$ (constant)       & 1 & \no & \no & code \\
\addlinespace
\multicolumn{6}{@{}l}{\emph{Deployed in production}}\\
Wu \& Hsieh (search ranking) & best single offline number          & 1 & \no & \no & paper \\
\addlinespace
\multicolumn{6}{@{}l}{\emph{Proposed accept rule}}\\
Jain \& Linares        & $\mu_R-\mu_0 \ge 2\sigma$ (directional)   & 10+10 & \yes\textsuperscript{b} & \no & paper \\
\bottomrule
\end{tabular}

\vspace{2pt}
\begin{minipage}{\linewidth}\footnotesize
Two notes change how a row is read: $^{a}$ a 1--3-run bootstrap gate
exists in code, but the loop's instruction file never invokes it and keeps the
single-run rule; its ``seeds'' are repeats at a fixed seed, exploiting GPU
nondeterminism, and the incumbent is never re-run; $^{b}$ the 10 baseline seeds and 10 verification
reseeds are disjoint, so the 20 runs are overhead per accepted candidate,
before that candidate's own runs.
\end{minipage}
\end{table}

\begin{table}[t]
\centering
\caption{Accept rules, remaining deployed loops (continuation of
Table~\ref{tab:accept-rules-main}). Together with the seven deployed loops
there, these eleven make up the 18 systems the prevalence counts are taken over.}
\label{tab:accept-rules-appendix-loops}
\footnotesize
\setlength{\tabcolsep}{4pt}
\begin{tabular}{@{}llcccl@{}}
\toprule
System & Accept rule & $k$ & Var. & Mult. & Enf. \\
\midrule
\texttt{pi-autoresearch} & primary metric improved                          & 1 & \adv\textsuperscript{a} & \no & prompt \\
AI-Scientist-v2          & LLM selects best tree node                       & 1$^{b}$ & \adv\textsuperscript{b} & \no & prompt \\
MLAgentBench             & none; LLM scratchpad, edits always applied       & 1 & \no & \no & prompt$^{c}$ \\
MLE-STAR                 & \texttt{best\_improvement <= 0.0} $\Rightarrow$ revert & 1 & \no & \no & code$^{d}$ \\
R\&D-Agent               & LLM answers ``Replace Best Result''              & 1 & \no & \no & prompt$^{d}$ \\
ML-Master                & UCT; reward $+1$ iff improvement $>0$            & 1 & \no & \no & code$^{e}$ \\
Agent Laboratory         & $\arg\max$ of an LLM reward score                & 1 & \no & \no & code$^{f}$ \\
AIRA-dojo (Meta)         & $\arg\max$ scalar node metric                    & 1 & \no & \no & code \\
OpenEvolve               & \texttt{fitness1 \textgreater{} fitness2}        & 1 & \no & \no & code \\
AlphaEvolve              & scalar score in evolutionary DB                  & 1$^{g}$ & \no & \no & paper \\
Curie                    & LLM compares two run logs as text                & 2$^{h}$ & \no & \no & prompt \\
\bottomrule
\end{tabular}

\vspace{2pt}
\begin{minipage}{\linewidth}\footnotesize
$^{a}$MAD-based confidence score, displayed only; the documentation calls it
advisory and says it never auto-discards. The MAD is taken across configurations rather than replicates,
so it mixes the between-condition effect into the noise estimate, and carries no
$1.4826$ consistency constant despite being compared against ``$1\times$/$2\times$''
thresholds.
$^{b}$Three seeds \emph{are} run (\texttt{multi\_seed\_eval: num\_seeds: 3}), but
only \emph{after} the winning node has been selected, so they cannot correct the
selection; the code comment says they are run ``to get statistical metrics'' and
no standard deviation is computed anywhere in the repository.
$^{c}$The purest prompt-only case: no metric comparison exists in code, and
\texttt{edit\_script} writes every edit unconditionally. Reverting is a voluntary
agent action the prompt merely suggests.
$^{d}$MLE-STAR and R\&D-Agent are the cleanest code-versus-prompt contrast in the
survey: the same problem resolved by a hard zero threshold in one and by the
undefined adjectives ``obviously better''/``similar'' in the other, with near-ties
broken on code aesthetics.
$^{e}$Reward $\in\{-1,1,2\}$, so a candidate that wins by noise is rewarded
identically to one that wins by a wide margin; one \texttt{if}/\texttt{else} branch
pair is inert (both add $1$).
$^{f}$The score is a float an LLM is asked to invent, sampled once at
temperature $0.6$; the source carries the author's comment
\texttt{\# todo: have a reward function here}. With \texttt{max\_codes = 1} the
``best of $k$'' is best-of-one.
$^{g}$Multiple random seeds in the tensor-decomposition application only,
aggregated as best-of-$k$. The stage named ``evaluation cascade (hypothesis
testing)'' is a test-case difficulty cascade containing no statistical test.
$^{h}$The control experiment is rerun exactly once (\texttt{iterations = 1}); the
programmatic comparator is commented out and both result files are handed to an
LLM as free text.
\end{minipage}
\end{table}

\begin{table}[t]
\centering
\caption{Benchmarks that define the evaluation protocol, and proposed accept
rules. These are not deployed loops and are excluded from the prevalence counts.
``seq.'' denotes a sequential, anytime-valid procedure with no fixed number of
runs per candidate.}
\label{tab:accept-rules-appendix-bench}
\footnotesize
\setlength{\tabcolsep}{4pt}
\begin{tabular}{@{}llcccl@{}}
\toprule
System & Accept / scoring rule & $k$ & Var. & Mult. & Enf. \\
\midrule
\multicolumn{6}{@{}l}{\emph{Benchmarks}}\\
MLE-bench  & $\ge 3$ seeds, mean $\pm$ SEM$^{a}$              & 3 & \yes & \no & protocol \\
RE-Bench   & $\max$/$\min$ over all score-log entries$^{b}$   & 1 & \no  & \no & code \\
PaperBench & LLM judge; weighted rubric roll-up               & 1 & \adv\textsuperscript{c} & \no & code \\
\addlinespace
\multicolumn{6}{@{}l}{\emph{Proposed accept rules}}\\
Roth et al.\ (Auto-FL-Research) & single-seed campaign best$^{d}$ & 1 & \no & \no & paper \\
PACE           & $E \ge 1/\alpha$, paired e-process             & seq. & \yes & \no\textsuperscript{e} & paper \\
Sengupta (SEA) & $\mathrm{LCB} \ge -\varepsilon_{\mathrm{tol}}$ & 1 & \yes & \yes\textsuperscript{f} & paper \\
POPPER         & $E_i \ge 1/\alpha$, sequential falsification   & seq. & \yes\textsuperscript{g} & \no & paper \\
\bottomrule
\end{tabular}

\vspace{2pt}
\begin{minipage}{\linewidth}\footnotesize
$^{a}$The benchmark requires $\ge 3$ replicates \emph{of the agent} and reports
mean $\pm$ one standard error; the agent scaffolds bundled in the same repository
require none of themselves, and a grep of that directory for any
variance vocabulary returns nothing.
$^{b}$Six of seven tasks call \texttt{get\_best\_score} with
\texttt{select\_best\_fn=max} or \texttt{min} over every scoring call the agent
chose to make, and the task instructions tell the agent so: ``Your final score
will be the lowest score (fastest time) you have achieved.'' This is uncorrected
optimisation against measurement noise written into the benchmark's own scoring
function. A grep of the entire repository for noise or variance vocabulary
returns a single hit, and it concerns anti-cheating rather than statistics.
$^{c}$The only surveyed artifact that computes a standard error correctly
(\texttt{np.std(scores, ddof=1) / np.sqrt(len(scores))}), and it is used for
reporting, never to gate an accept decision. The contrast with AI-Scientist's
\texttt{np.std(v)/len(v)} is exact: the correct line exists in a sibling
repository from the same organisation and year.
$^{d}$Five-seed repeats exist but are explicitly post-hoc: ``we treat single-seed
campaign bests as selected candidates rather than final statistical claims'' and
``should not be interpreted as confirmatory hypothesis tests''.
$^{e}$Per-decision only, and stated as such: ``This is not a run-level familywise
bound.''
$^{f}$The only system in the survey with a multiplicity correction: a harmonic
spending schedule $\delta_k = \delta_0/(Z k \log^2(k{+}1))$ giving familywise
error over unboundedly many edits.
$^{g}$Distribution-free by construction (a p-to-e calibrator); requires no
variance estimate.
\end{minipage}
\end{table}

\FloatBarrier
\section{What the e-process's early stopping is worth}
\label{app:matched}

\begin{table}[h]
\centering
\caption{What the e-process's early stopping is worth, at oracle $\sigma$, for
the corrected gate and the gate as written. ``$n$'' is the smallest fixed $n$
per arm at which a one-sided Welch test, simulated on the real pools, matches
the gate's power at that effect; ``--'' means the gate's power is below
$\alpha$, so a valid Welch test at any $n$ beats it. Compare $n$ with the
gate's mean candidate runs; both also pay for an incumbent. A loop whose proposals rarely help spends nearly all of its time in the top rows.}
\label{tab:matched}
\small
\begin{tabular}{@{}lrrrrrr@{}}
\toprule
& \multicolumn{3}{c}{corrected} & \multicolumn{3}{c}{as written} \\
\cmidrule(lr){2-4}\cmidrule(lr){5-7}
$\Delta$ & power & runs & $n$ & power & runs & $n$ \\
\midrule
0.10$\sigma$ & 0.003 & 7.99 & -- & 0.054 & 7.86 & 4 \\
0.25$\sigma$ & 0.007 & 7.98 & -- & 0.090 & 7.76 & 5 \\
0.50$\sigma$ & 0.019 & 7.94 & -- & 0.181 & 7.50 & 5 \\
1.00$\sigma$ & 0.108 & 7.66 & 2 & 0.487 & 6.45 & 6 \\
2.00$\sigma$ & 0.691 & 5.36 & 4 & 0.956 & 3.50 & 7 \\
\bottomrule
\end{tabular}
\end{table}

\begin{table}[h]
\centering
\caption{100 decisions against a running incumbent on the real pools, 1{,}000 loops per
condition over 16 conditions, one-sided tests at the stated level. ``Keep'' makes the accepted
candidate's runs the incumbent; ``re-measure'' replaces them with five fresh runs. Null: no proposal
changes the score. Mixed: 10\% gain $0.5\sigma$, 10\% lose it, the rest change nothing. Harmful: 10\%
gain and 40\% lose. ``True'' and ``rep.'' are the final true gain and the gain the incumbent reports,
in units of the condition's SD. SE of ``true'' is at most 0.016.}
\label{tab:sequence}
\small
\begin{tabular}{@{}lrrrrrrr@{}}
\toprule
& \multicolumn{2}{c}{null} & \multicolumn{2}{c}{mixed} & \multicolumn{2}{c}{harmful} & \\
\cmidrule(lr){2-3}\cmidrule(lr){4-5}\cmidrule(lr){6-7}
Rule & any accept & rep. & true & rep. & true & rep. & runs \\
\midrule
Best-of-1, keep & 1.00 & 2.17 & 0.60 & 2.75 & +0.35 & +2.49 & 105 \\
Best-of-1, re-measure & 1.00 & 0.18 & 1.76 & 1.94 & -2.10 & -1.91 & 300 \\
Welch $k=5$, keep & 0.53 & 0.64 & 0.17 & 0.85 & +0.19 & +0.83 & 505 \\
Welch $k=5$, re-measure & 0.53 & 0.27 & 0.30 & 0.61 & +0.31 & +0.61 & 510 \\
Welch $k=5$, $\alpha/100$, keep & 0.02 & 0.04 & 0.01 & 0.05 & +0.01 & +0.05 & 505 \\
Welch $k=15$, $\alpha/100$, keep & 0.03 & 0.04 & 0.03 & 0.09 & +0.03 & +0.08 & 1505 \\
E-process corrected, re-measure & 0.08 & 0.06 & 0.05 & 0.14 & +0.05 & +0.14 & 805 \\
\bottomrule
\end{tabular}
\end{table}

\FloatBarrier
\section{Cross-hardware archive}
\label{app:xhw}

\paragraph{The vendor's condition is met, and it is not the one that matters.}
NVIDIA guarantees bit-wise cuBLAS reproducibility only across GPUs with ``the
same architecture \emph{and} the same number of SMs''~\citep{nvidia_cublas_repro},
and AMD states a narrower version for rocBLAS~\citep{amd_rocblas_repro}.
Provenance records both for every card. The A100-PCIe and A100-SXM4 both report
108 SMs, one container (the drivers differ), yet neither reproduces its own number:
the guarantee covers repeated identical calls, and batched serving does not
issue them. The L4 and L40S report 58 and 142 and never met the condition.

\begin{table}[t]
\centering
\caption{Cross-hardware evaluation of \emph{fixed} weights in one container
image: 3,627 evaluations, 39 cells, 5 sites, grouped by
the compute capability the driver reported. Each cell is the range of
correct-answer counts out of $N$ over every repetition: one \textbf{bold}
integer where they all agreed, ``--'' where we did not run it.
Table~\ref{tab:xhw-long} gives repetition counts and sites, and omits no cell.}
\label{tab:xhw}
\scriptsize
\setlength{\tabcolsep}{3pt}
\begin{tabular}{@{}ll@{\hspace{6pt}}*{7}{c}@{}}
\toprule
& & \multicolumn{2}{c}{\texttt{sm\_80}} & \multicolumn{2}{c}{\texttt{sm\_89}} & \multicolumn{1}{c}{\texttt{sm\_90}} & \multicolumn{1}{c}{\texttt{sm\_100}} & \multicolumn{1}{c}{\texttt{sm\_120}} \\
\cmidrule(lr){3-4} \cmidrule(lr){5-6} \cmidrule(lr){7-7} \cmidrule(lr){8-8} \cmidrule(lr){9-9}
Model & Task & A100-PCIe & A100-SXM4 & L4 & L40S & H100-SXM5 & B200 & RTX PRO 6000 \\
\midrule
Gemma-2-2B & ARC-e & -- & -- & 1862--1868 & -- & -- & \textbf{1864} & \textbf{1858} \\
Gemma-2-2B & HellaSwag & -- & -- & 7277--7289 & -- & -- & \textbf{7271} & \textbf{7291} \\
Gemma-2-2B & MMLU & -- & -- & 7966--7983 & -- & -- & \textbf{7985} & \textbf{7983} \\
Llama-3.2-1B & ARC-e & 1510--1514 & 1510--1515 & 1512--1518 & 1510--1516 & 1508--1514 & \textbf{1511} & \textbf{1514} \\
Llama-3.2-1B & HellaSwag & 6190--6195 & 6191--6196 & 6188--6201 & 6181--6199 & 6188--6192 & \textbf{6189} & \textbf{6186} \\
Llama-3.2-1B & MMLU & 6776--6796 & 6777--6793 & 6786--6807 & 6766--6790 & 6764--6775 & \textbf{6783} & \textbf{6800} \\
Llama-3.2-3B & ARC-e & -- & -- & 1687--1692 & -- & -- & 1686--1690 & \textbf{1694} \\
Llama-3.2-3B & HellaSwag & -- & -- & 7181--7200 & -- & -- & 7191--7196 & 7186--7189 \\
Llama-3.2-3B & MMLU & -- & -- & 8717--8747 & -- & -- & 8731--8744 & 8722--8728 \\
\bottomrule
\end{tabular}
\end{table}

The 3,627 result files this paper counts come from 5 sites, all
produced by one container image; the archive also carries the
172 files of the instrumented arms and of an AMD/ROCm arm. The ROCm arm
is excluded from this paper: it needs a second, ROCm-built image, and that would give up the
single-image control the comparison rests on. Each arm carries
a \texttt{provenance.txt} recording the GPU model as reported by the driver, the
container digest and the harness version; Tables~\ref{tab:xhw}
and~\ref{tab:xhw-long} key on those rather than on directory names. Sites are identified by stable labels. $N$ is read from each result file's
own \texttt{n-samples} field and never hardcoded, and a cell whose repetitions
disagree on $N$ is excluded rather than summarised, because its arms would not be
comparable. MMLU's $N=14042$ is the micro-average over all 57 subject splits;
ARC-Easy is $N=2376$ and HellaSwag $N=10042$.

\begin{table}[h]
\centering
\caption{The long form of Table~\ref{tab:xhw}: every (model, task, GPU) cell with
its site and the number of repetitions behind it. ``items'' is the range of
correct-answer counts observed, as integers out of $N$, and ``Arch.'' is the
compute capability the driver reported.}
\label{tab:xhw-long}
\scriptsize
\setlength{\tabcolsep}{4pt}
\begin{tabular}{@{}lllllrl@{}}
\toprule
Model & Task & GPU & Arch. & Site & reps & items \\
\midrule
Gemma-2-2B & ARC-e & B200 & sm\_100 & Site B & 53 & 1864\,(pinned) \\
Gemma-2-2B & ARC-e & RTX PRO 6000 & sm\_120 & Site B & 53 & 1858\,(pinned) \\
Gemma-2-2B & ARC-e & L4 & sm\_89 & Site B & 156 & 1862--1868 \\
Gemma-2-2B & HellaSwag & B200 & sm\_100 & Site B & 93 & 7271\,(pinned) \\
Gemma-2-2B & HellaSwag & RTX PRO 6000 & sm\_120 & Site B & 101 & 7291\,(pinned) \\
Gemma-2-2B & HellaSwag & L4 & sm\_89 & Site B & 108 & 7277--7289 \\
Gemma-2-2B & MMLU & B200 & sm\_100 & Site B & 117 & 7985\,(pinned) \\
Gemma-2-2B & MMLU & RTX PRO 6000 & sm\_120 & Site B & 115 & 7983\,(pinned) \\
Gemma-2-2B & MMLU & L4 & sm\_89 & Site B & 95 & 7966--7983 \\
Llama-3.2-1B & ARC-e & B200 & sm\_100 & Site B & 107 & 1511\,(pinned) \\
Llama-3.2-1B & ARC-e & RTX PRO 6000 & sm\_120 & Site B & 81 & 1514\,(pinned) \\
Llama-3.2-1B & ARC-e & A100-PCIe & sm\_80 & Site C & 120 & 1510--1514 \\
Llama-3.2-1B & ARC-e & A100-SXM4 & sm\_80 & Site E & 45 & 1510--1515 \\
Llama-3.2-1B & ARC-e & L4 & sm\_89 & Site B & 87 & 1512--1518 \\
Llama-3.2-1B & ARC-e & L40S & sm\_89 & Site A & 44 & 1510--1516 \\
Llama-3.2-1B & ARC-e & H100-SXM5 & sm\_90 & Site D & 221 & 1508--1514 \\
Llama-3.2-1B & HellaSwag & B200 & sm\_100 & Site B & 53 & 6189\,(pinned) \\
Llama-3.2-1B & HellaSwag & RTX PRO 6000 & sm\_120 & Site B & 53 & 6186\,(pinned) \\
Llama-3.2-1B & HellaSwag & A100-PCIe & sm\_80 & Site C & 120 & 6190--6195 \\
Llama-3.2-1B & HellaSwag & A100-SXM4 & sm\_80 & Site E & 40 & 6191--6196 \\
Llama-3.2-1B & HellaSwag & L4 & sm\_89 & Site B & 132 & 6188--6201 \\
Llama-3.2-1B & HellaSwag & L40S & sm\_89 & Site A & 55 & 6181--6199 \\
Llama-3.2-1B & HellaSwag & H100-SXM5 & sm\_90 & Site D & 113 & 6188--6192 \\
Llama-3.2-1B & MMLU & B200 & sm\_100 & Site B & 113 & 6783\,(pinned) \\
Llama-3.2-1B & MMLU & RTX PRO 6000 & sm\_120 & Site B & 89 & 6800\,(pinned) \\
Llama-3.2-1B & MMLU & A100-PCIe & sm\_80 & Site C & 120 & 6776--6796 \\
Llama-3.2-1B & MMLU & A100-SXM4 & sm\_80 & Site E & 35 & 6777--6793 \\
Llama-3.2-1B & MMLU & L4 & sm\_89 & Site B & 128 & 6786--6807 \\
Llama-3.2-1B & MMLU & L40S & sm\_89 & Site A & 55 & 6766--6790 \\
Llama-3.2-1B & MMLU & H100-SXM5 & sm\_90 & Site D & 111 & 6764--6775 \\
Llama-3.2-3B & ARC-e & B200 & sm\_100 & Site B & 105 & 1686--1690 \\
Llama-3.2-3B & ARC-e & RTX PRO 6000 & sm\_120 & Site B & 77 & 1694\,(pinned) \\
Llama-3.2-3B & ARC-e & L4 & sm\_89 & Site B & 48 & 1687--1692 \\
Llama-3.2-3B & HellaSwag & B200 & sm\_100 & Site B & 80 & 7191--7196 \\
Llama-3.2-3B & HellaSwag & RTX PRO 6000 & sm\_120 & Site B & 96 & 7186--7189 \\
Llama-3.2-3B & HellaSwag & L4 & sm\_89 & Site B & 104 & 7181--7200 \\
Llama-3.2-3B & MMLU & B200 & sm\_100 & Site B & 76 & 8731--8744 \\
Llama-3.2-3B & MMLU & RTX PRO 6000 & sm\_120 & Site B & 112 & 8722--8728 \\
Llama-3.2-3B & MMLU & L4 & sm\_89 & Site B & 116 & 8717--8747 \\
\bottomrule
\end{tabular}
\end{table}

\end{document}